%% file: main.tex
\pdfoutput=1
\documentclass[journal]{IEEEtran}

\usepackage{cite}
\usepackage{amsmath,amssymb,mathtools,bm}
\usepackage{dsfont}
\usepackage{graphicx}
\usepackage{booktabs,array}
\usepackage{xcolor}
\usepackage{float}
\usepackage{tikz}
\usepackage{pgfplots}
\usepackage{url}
\usepackage[colorlinks=true,linkcolor=black,citecolor=black,urlcolor=blue]{hyperref}
\pgfplotsset{compat=1.16}
\usetikzlibrary{positioning,arrows.meta,fit,backgrounds,calc,patterns}
\usepgfplotslibrary{groupplots}

\newcommand{\citep}{\cite}

\definecolor{cPRISM}{HTML}{0072B2}
\definecolor{cMPR}{HTML}{E69F00}
\definecolor{cLM}{HTML}{CC79A7}
\definecolor{cAMP}{HTML}{009E73}
\pgfplotsset{prismfig/.style={
    font=\scriptsize, tick label style={font=\scriptsize}, label style={font=\scriptsize},
    legend style={font=\scriptsize, draw=none, fill=none}, legend cell align=left,
    axis line style={black!60}, tick style={black!60}, ymajorgrids, grid style={black!12}}}

\newcommand{\wrap}{\operatorname{wrap}}

\begin{document}

\title{PRISM: A Gait-Preserving Fourier Motion Prior for Quadrupedal Locomotion on Complex Terrain}

\author{Haozhe~Xu, Hongrui~Sang, Wenhao~Feng, Chenhui~Dong, Yifei~Zhao, Zhipeng~Wang, and~Bin~He%
\thanks{This work was supported by the Natural Science Foundation of Shanghai under Grant No. 25ZR1402185. \textit{(Corresponding authors: Hongrui Sang; Bin He.)}}%
\thanks{Haozhe Xu, Wenhao Feng, Zhipeng Wang, and Bin He are with the College of Electronics and Information Engineering, Tongji University, Shanghai 201804, China, and also with the State Key Laboratory of Autonomous Intelligent Unmanned Systems, Shanghai 201210, China (e-mail: 1910633@tongji.edu.cn; 2210600@tongji.edu.cn; wangzhipeng@tongji.edu.cn; hebin@tongji.edu.cn).}%
\thanks{Hongrui Sang is with the School of Logistics Engineering, Shanghai Maritime University, Shanghai 201306, China (e-mail: hrsang@shmtu.edu.cn).}%
\thanks{Chenhui Dong and Yifei Zhao are with the State Key Laboratory of Autonomous Intelligent Unmanned Systems, Shanghai 201210, China, and also with the Frontiers Science Center for Intelligent Autonomous Systems, Shanghai 201210, China (e-mail: chdong@tongji.edu.cn; yifei\_zhao@tongji.edu.cn).}}

\markboth{}{Xu \MakeLowercase{\textit{et al.}}: PRISM: A Gait-Preserving Fourier Motion Prior for Quadrupedal Locomotion on Complex Terrain}

\maketitle

\begin{abstract}
Quadrupedal animals cross varied terrain with natural, efficient gaits such as walk, pace, and trot. Motion capture lets legged robots learn these gaits, yet such data mostly come from flat ground. On complex terrain, controllers that imitate the recorded motion either fall or drift into another gait, losing the benefits of the commanded one. We present PRISM, a Fourier motion prior that carries flat-ground animal gaits onto complex terrain without additional data. In a Fourier description of each limb's motion, the phases represent the relative timing of the limbs, and the amplitudes and offsets represent the motion shape, which has to adapt to the terrain. Applying this description to dog motion capture, we identify the inter-limb phase relations that distinguish the gaits. A skill policy is pretrained on the same data to reproduce each gait from a Fourier latent command. On terrain, PRISM locks the phase relations of the commanded gait in this command and lets a terrain policy adjust only its amplitudes and offsets, together with bounded joint corrections. Across eight simulated terrains, PRISM keeps the commanded gait in 83\% of strides at 99\% success, over twice the best motion prior. On a real Unitree Go2, PRISM reproduces the gaits of the dogs with mean touchdown phases within 0.09 cycles of theirs and preserves the commanded gait on stairs with 20\,cm risers, gravel, sand, and uneven blocks. Videos and code are available at \href{https://prism-locomotion.github.io}{prism-locomotion.github.io}.
\end{abstract}


\input{sec/01_introduction}
\input{sec/02_related_work}
\input{sec/03_problem}
\input{sec/05_method}
\input{sec/07_experimental_design}
\input{sec/08_results}
\input{sec/09_real_world}
\input{sec/10_discussion}
\input{sec/11_conclusion}

\bibliographystyle{IEEEtran}
\bibliography{prism_refs}

\clearpage
\onecolumn
\setcounter{section}{0}\setcounter{figure}{0}\setcounter{table}{0}
\renewcommand{\thesection}{S\arabic{section}}
\renewcommand{\thetable}{S\arabic{table}}
\renewcommand{\thefigure}{S\arabic{figure}}
\makeatletter
\renewcommand{\theHsection}{supp.\arabic{section}}
\renewcommand{\theHtable}{supp.\arabic{table}}
\renewcommand{\theHfigure}{supp.\arabic{figure}}
\makeatother

\begin{center}
{\LARGE Supplementary Material\par}
\vspace{6pt}
{\large PRISM: A Gait-Preserving Fourier Motion Prior for Quadrupedal Locomotion on Complex Terrain\par}
\end{center}
\vspace{6pt}

\input{sec/supplementary}

\end{document}

%% file: sec/01_introduction.tex
\section{Introduction}\label{sec:intro}

\IEEEPARstart{Q}{uadrupedal} animals move using a small set of distinct gaits, such as walk, pace, and trot, chosen for clear functional reasons. Each gait minimizes metabolic energy within a characteristic speed range~\citep{hoyt1981energetics} and regulates peak limb loads~\citep{farley1991mechanical}. Legged robots exhibit a similar dependence of energetic efficiency and stability on gait choice~\citep{fu2021minimizing,yang2021gait,bellegarda2024allgaits,shafiee2024viability}. Animals maintain these gaits beyond flat ground. Dogs climb stairs and cross rough terrain at a walk by increasing joint excursions with only modest limb retiming~\citep{durant2011stairs,wilshin2017longitudinal}. A robot that preserves its commanded gait across complex terrain can similarly retain the mechanical and energetic benefits of that gait while remaining predictable for operators and downstream planners.

\begin{figure*}[!t]
  \centering
  \includegraphics[width=\textwidth]{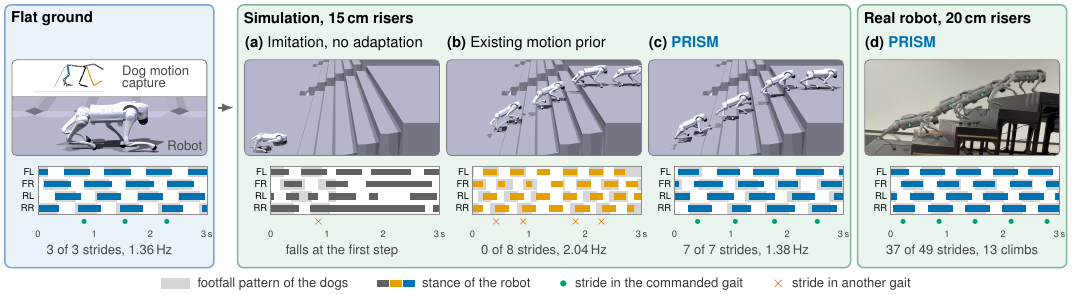}
  \caption{A walk learned from flat-ground dog motion capture is commanded on stairs. (a)~Imitation without terrain adaptation falls at the first step. (b)~An existing motion prior (MPR~\citep{zhang2025mpr}) climbs the stairs with another gait. (c)~PRISM climbs while maintaining the walk. (d)~PRISM preserves the walk on the real robot. Each diagram compares 3\,s of foot contacts against the footfall pattern of the dogs, with dots marking strides that match the commanded gait and crosses marking mismatches. Numbers below each diagram report matching strides and stride frequency, or the number of climbs in (d). In (d), the image and the contact diagram are taken from two separate climbs, with stance inferred from joint encoders.}
  \label{fig:teaser}
\end{figure*}

Reinforcement learning has enabled legged robots to traverse stairs, slopes, and rubble~\citep{lee2020learning,kumar2021rma,miki2022learning}, yet the resulting leg movements emerge as by-products of reward shaping and seldom resemble animal gaits. Imitation learning from retargeted animal motion capture reproduces natural, commandable gaits~\citep{peng2020imitating,escontrela2022amp,han2024lifelike,liu2025skill}, but these recordings are collected almost exclusively on flat ground~\citep{wang2026latentmimic}. When deployed on uneven terrain, policies trained on such data either fall or drift into an uncommanded gait~\citep{zhang2025mpr,wang2026latentmimic} (Fig.~\ref{fig:teaser}a, b). Transferring gaits learned from flat-ground motion capture onto complex terrain without losing them remains an open challenge.

Preserving a commanded gait on complex terrain creates two competing demands. The limbs must depart from the flat-ground reference to clear steps and adjust body pitch, while the inter-limb footfall pattern must stay consistent with the recorded gait. Existing methods typically satisfy only one of these demands. Whole-motion imitation methods, whether tracking reference clips~\citep{peng2018deepmimic,peng2020imitating} or matching state-transition distributions with adversarial discriminators~\citep{peng2021amp,escontrela2022amp,wu2023amp}, penalize all deviations from flat-ground data, including the adjustments that the terrain requires, causing commanded gaits to fail on stairs~\citep{liu2025skill}. Latent motion priors relax this rigidity by encoding whole-body motion into a latent space~\citep{starke2022deepphase,li2024fld} and allowing a terrain policy to modify the latent command~\citep{zhang2025mpr} or match the reference only in distribution~\citep{wang2026latentmimic}. Although this enables reliable terrain traversal, nothing constrains the gait timing, and the policy can collapse to a single gait~\citep{zhang2025mpr}. Conversely, explicit rhythm generators such as central pattern generators (CPGs) and contact clocks~\citep{iscen2018pmtg,bellegarda2022cpgrl,bellegarda2024allgaits,siekmann2021periodic,margolis2022wtw} enforce footfall timing directly, but they rely on hand-crafted timing schedules and limb trajectories instead of learning natural motions from animals. The first two data-driven families share a single underlying limitation. Because they encode whole-body motion as an inseparable unit, constraining inter-limb timing also restricts the shape of each limb trajectory, which the terrain must be free to change. In addition, encouraging gait adherence only through a reward allows the policy to sacrifice the commanded gait in favor of traversal on difficult terrain.

These two demands, however, govern distinct properties of periodic locomotion, namely \emph{gait identity} and \emph{motion shape}. Gait identity is defined by the relative timing among the limbs~\citep{hildebrand1965symmetrical}. Motion shape encompasses foot clearance, stride length, and body posture, which are the quantities that terrain primarily alters. In a per-limb Fourier representation, these two properties separate naturally into phases, which capture timing, and amplitudes and offsets, which capture shape. Building on this decomposition, we introduce PRISM, a \emph{phase-relation-invariant, shape-modulated} Fourier motion prior that preserves commanded animal gaits across complex terrain. A skill policy pretrained on flat-ground dog motion capture reproduces each gait from a Fourier latent command~\citep{li2024fld}, while a shape-invariant per-limb phase representation extracts the defining inter-limb phase relations directly from the same dataset. During terrain traversal, PRISM locks these phase relations in the latent command for the commanded gait and lets the terrain policy modulate only the latent amplitudes and offsets, together with bounded joint residuals. The same phase representation monitors the executed motion and rewards adherence to the animal phase relations. This separation anchors the gait identity in the structure of the controller instead of leaving it to a reward, while the motion shape adapts within the motions learned from the animal. For real-world deployment, the controller is distilled into a student controller that relies only on joint encoders and an inertial measurement unit (IMU).

The main contributions of this paper are summarized as follows.
\begin{enumerate}
\item We propose PRISM, a hierarchical Fourier motion prior that transfers animal gaits learned from flat-ground motion capture to complex terrain without additional motion data. By fixing inter-limb phase relations structurally in the controller, PRISM enables a terrain policy to adapt only the motion shape.
\item We introduce a shape-invariant Fourier phase map that assigns one phase to each limb. This representation disentangles gait identity from motion shape, identifies the defining inter-limb phase relations directly from animal data, and provides a gait reward that remains accurate under terrain-induced kinematic changes.
\item We validate PRISM against five baselines across eight simulated terrain types, showing that it preserves the commanded gait in more than twice as many strides as the strongest baseline at comparable traversal success and with the smallest rise in energy cost on stairs. Deployed on a Unitree Go2 using only proprioceptive sensing, PRISM maintains commanded walk, pace, and trot gaits on stairs with 20\,cm risers, a slope, gravel, sand, and uneven blocks.
\end{enumerate}

%% file: sec/02_related_work.tex
\section{Related work}\label{sec:related}

\emph{Learning locomotion on complex terrain.}\label{sec:related-terrain} Massively parallel reinforcement learning~\citep{makoviychuk2021isaac,rudin2022parallel} has made legged robots reliable on complex terrain. Privileged learning distills a terrain-aware teacher into a proprioceptive student~\citep{lee2020learning,kumar2021rma}, with subsequent work incorporating concurrent state estimation~\citep{ji2022concurrent} and exteroceptive perception~\citep{miki2022learning,agarwal2023legged}. Across this literature, gait patterns are shaped only indirectly through regularization, emerging from objectives such as energy minimization~\citep{fu2021minimizing} or viability~\citep{shafiee2024viability}. By contrast, our work treats the gait as an explicit user command to be preserved throughout terrain traversal.

\emph{Rhythm generators and gait-conditioned control.}\label{sec:related-rhythm} Explicit rhythm generation offers a direct mechanism for commanding gaits. Central pattern generators (CPGs) model spinal neural circuits that produce rhythmic motor patterns~\citep{ijspeert2008cpg} and generalize to multi-legged platforms~\citep{yu2026hopfield}. Combining reinforcement learning with rhythm and trajectory generators enables adaptive locomotion~\citep{iscen2018pmtg,bellegarda2022cpgrl}, traversal of rough terrain, slopes, and stairs~\citep{huang2025hexapod}, and switching across quadrupedal gaits via oscillator coupling adjustments~\citep{bellegarda2024allgaits}. Related methods enforce gait timing using clock-based or phase-guided rewards~\citep{siekmann2021periodic,margolis2022wtw,ntagkas2025pgtt}, learn gait-switching policies~\citep{yang2021gait}, or parameterize joint trajectories with command-conditioned Fourier series~\citep{jia2026harmonic}. In all these approaches, however, oscillator couplings, contact schedules, and leg trajectories are either hand-designed or shaped purely by task rewards, often requiring manual tuning for new environments~\citep{margolis2022wtw}. PRISM retains explicit timing control while deriving both the inter-limb timing and limb kinematics directly from animal motion capture.

\emph{Motion imitation and motion priors.}\label{sec:related-priors} Animal motion capture supplies the natural gaits and limb kinematics that hand-crafted generators lack. Frame-by-frame tracking policies reward close adherence to reference clips~\citep{peng2018deepmimic,peng2020imitating}, while adversarial motion priors (AMP) match state-transition distributions using a learned discriminator~\citep{peng2021amp,escontrela2022amp,wu2023amp}. Conditioning the discriminator on gait labels yields multiple commandable gaits~\citep{liu2025skill}, and generative models pretrained on dog motion capture further broaden the skill repertoire~\citep{han2024lifelike}. Because these methods imitate whole-body motion, the kinematic adjustments that terrain requires are penalized alongside gait deviations~\citep{wu2023amp,liu2025skill}. Latent motion priors ease this rigidity by letting a high-level policy operate in a learned latent space~\citep{bohez2022imitate}. MPR~\citep{zhang2025mpr} pretrains a low-level policy on flat-ground dog motion conditioned on Fourier latent dynamics (FLD)~\citep{li2024fld}, then trains a perceptive high-level policy that outputs full latent commands and joint residuals on rough terrain. LatentMimic~\citep{wang2026latentmimic} instead matches the marginal latent distribution of the reference motion. Although both traverse rough terrain using flat-ground data alone, their priors encode the whole body, leaving adherence to a commanded gait coupled with overall motion shape. PRISM isolates and constrains only the phase quantities defining gait identity, keeping the remaining motion shape free to adapt.

\emph{Periodic and Fourier motion representations.}\label{sec:related-phase} Preserving a gait through a motion prior depends fundamentally on how periodic motion is represented. In character animation, mode-adaptive networks handle diverse quadrupedal footfall patterns without explicit phase labels~\citep{zhang2018mann}, and local motion phases assign individual phases to limbs from contact events~\citep{starke2020local}. DeepPhase~\citep{starke2022deepphase} removed the need for contact labels by training a periodic autoencoder whose latent channels act as sinusoids parameterized by frequency, amplitude, offset, and phase, and FLD~\citep{li2024fld} added forward latent dynamics to propagate phase over time. Such phase manifolds have supported expressive dance generation~\citep{watanabe2025dfm} and cross-morphology motion alignment~\citep{li2024walkthedog}, while variational encoders have been used to disentangle gait attributes such as swing height and stride length~\citep{mitchell2023vaeloco}. Because these learned manifolds encode whole-body periodicity, they do not separate the periodic quantities that identify a gait from those that must adapt to terrain. We address this gap with an analytic per-limb Fourier phase map.

%% file: sec/03_problem.tex
\section{Preliminaries and problem formulation}\label{sec:problem}

\emph{Task setting.}\label{sec:problem-task} We consider a 12-DoF quadruped robot receiving a user command $c=(g,v_x,\omega_z)$, where $g\in\mathcal{G}=\{\text{walk},\text{pace},\text{trot}\}$ denotes the target gait, $v_x$ the forward velocity, and $\omega_z$ the yaw rate. Locomotion is modeled as a partially observable Markov decision process and solved via proximal policy optimization (PPO)~\citep{schulman2017ppo} in physics simulation. At 50\,Hz, the policy maps observations to joint position targets, which a proportional--derivative (PD) controller converts into joint torques. Proprioception consists of joint encoder readings and IMU measurements. The objective is to track $v_x$ and $\omega_z$ across diverse terrain while maintaining the commanded gait $g$.

\emph{Fourier latent dynamics.}\label{sec:problem-fld} PRISM builds on Fourier latent dynamics (FLD)~\citep{li2024fld}, a periodic autoencoder~\citep{starke2022deepphase} that compresses a window of whole-body motion into $n_c$ sinusoidal latent channels. Each channel is parameterized by its frequency $f_i$, phase $\phi_i$, amplitude $\alpha_i$, and offset $\beta_i$. Under FLD, frequency, amplitude, and offset remain constant across a short segment while phase evolves linearly at rate $f_i$, i.e., $\phi_i(t+\Delta t)=\phi_i(t)+f_i\,\Delta t$. A motion segment is represented by the latent command $\bm{\ell}=(\bm{\phi},\bm{f},\bm{\alpha},\bm{\beta})\in\mathbb{R}^{4n_c}$, and a low-level \emph{skill policy} conditioned on $\bm{\ell}$ can be trained to reproduce the encoded motion~\citep{li2024fld,zhang2025mpr}. Because the encoder operates on whole-body states, each latent channel mixes the dynamics of multiple joints and limbs.

\emph{Problem statement.}\label{sec:problem-statement} A quadrupedal gait is characterized by the relative timing of its four limbs, classically expressed as foot touchdown phases in fractions of the stride cycle~\citep{hildebrand1965symmetrical}. Relative to the front-left (FL) foot, ideal touchdown phases for the front-right (FR), rear-left (RL), and rear-right (RR) feet are $(0.50, 0.75, 0.25)$ cycles in a lateral-sequence walk, $(0.50, 1.00, 0.50)$ cycles in a pace (the two legs of each side moving in unison), and $(0.50, 0.50, 0.00)$ cycles in a trot (diagonal legs moving in unison). We define \emph{gait identity} as the subset of periodic motion quantities that distinguishes gaits from one another, with target values $\bm{\psi}^\ast_g$ for gait $g$, and \emph{motion shape} as all remaining kinematic quantities, including foot clearance, stride length, and body posture. Given flat-ground animal motion capture and a simulated robot, our goal is a controller that traverses complex terrain for any command $c$, maintains the executed gait identity at $\bm{\psi}^\ast_g$, and adapts motion shape as terrain demands. Achieving this requires both a shape-invariant representation for reading gait identity (Section~\ref{sec:method-phasemap}) and a controller architecture that preserves gait identity independently of task-reward trade-offs (Section~\ref{sec:method-adapt}).

%% file: sec/05_method.tex
\section{PRISM}\label{sec:method}

\begin{figure*}[!t]
\centering
\includegraphics[width=\textwidth]{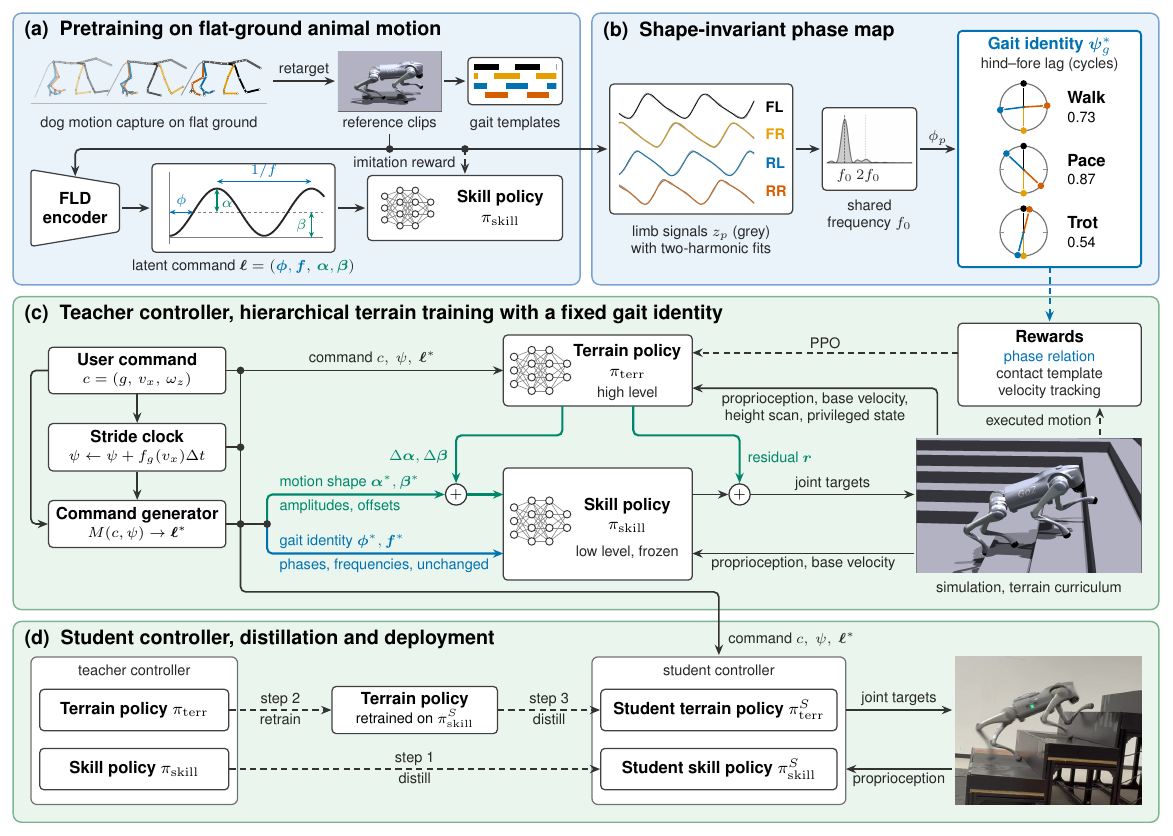}
\caption{Overview of PRISM. (a) A skill policy $\pi_{\mathrm{skill}}$ learns flat-ground gaits from retargeted dog motion capture and is driven by a Fourier latent command $\bm{\ell}$. (b) The per-part phase map assigns one phase to each limb. The inter-limb phase relations and the stride-frequency law $f_g(v)$ form the gait identity $\bm{\psi}^\ast_g$. (c) In the teacher controller, the phases and frequencies of the generated command $\bm{\ell}^\ast$ pass unchanged to the frozen skill policy, while the terrain policy $\pi_{\mathrm{terr}}$ modulates only the amplitudes and offsets and adds a bounded joint residual $\bm{r}$. (d) Both policies are distilled into a student controller that uses proprioception only. Blue indicates gait identity, green indicates motion shape, and dashed arrows denote training-only signals.}
\label{fig:overview}
\end{figure*}

Fig.~\ref{fig:overview} illustrates the PRISM framework.\label{sec:method-overview} First, a skill policy learns the gaits of the dogs on flat ground from retargeted motion capture (Sections~\ref{sec:impl-data} and~\ref{sec:method-skill}). Next, a per-limb phase map extracts the gait identity directly from the same dataset (Section~\ref{sec:method-phasemap}). A terrain policy then adapts motion shape to complex terrain while keeping gait identity locked (Section~\ref{sec:method-adapt}). Finally, both policies are distilled into a student controller that uses proprioception only (Section~\ref{sec:method-deploy}).

\subsection{Motion data and gait templates}\label{sec:impl-data}

PRISM uses only flat-ground animal motion capture. We combine locomotion clips from the mode-adaptive neural network (MANN) dog dataset~\citep{zhang2018mann}\footnote{\url{https://github.com/sebastianstarke/AI4Animation}} with the dog motion capture of Han et~al.~\citep{han2024lifelike}\footnote{\url{https://github.com/Tencent-RoboticsX/lifelike-agility-and-play}}. Each clip is retargeted to the Unitree Go2 by uniformly scaling body trajectories and hip-relative foot paths to the robot dimensions, solving inverse kinematics for joint angles, and applying a 10\,Hz low-pass filter. Retargeting preserves the timing properties, including footfall sequence, inter-limb phase relations, duty factors, and speed-dependent stride frequency, while scaling step lengths and foot clearances to the robot morphology. Including left--right mirrored clips, the dataset totals 61.5\,min of 50\,Hz motion across 200 clips.

\begin{table*}[!t]
\caption{Gait templates measured from retargeted dog motion capture. Touchdown phases are reported in stride cycles relative to the front-left foot (mean $\pm$ standard deviation over strides) for the front-right (FR), rear-left (RL), and rear-right (RR) feet, and $v$ denotes forward speed in m/s.}
\label{tab:templates}
\small
\begin{tabular*}{\linewidth}{@{\extracolsep{\fill}}lcccccccc@{}}
\toprule
 & & \multicolumn{3}{c}{Touchdown phase (cycles)} & \multicolumn{2}{c}{Duty factor} & Stride frequency & Speed range \\
\cmidrule(lr){3-5}\cmidrule(lr){6-7}
Gait & Strides & FR & RL & RR & Fore & Hind & $f_g(v)$ (Hz) & (m/s) \\
\midrule
Walk & 733 & $0.50\pm0.05$ & $0.78\pm0.08$ & $0.28\pm0.10$ & 0.61 & 0.54 & $0.77+0.88v$ & 0.23--1.11 \\
Pace & 956 & $0.50\pm0.03$ & $0.95\pm0.04$ & $0.44\pm0.06$ & 0.59 & 0.51 & $0.85+0.71v$ & 0.36--1.12 \\
Trot & 314 & $0.50\pm0.04$ & $0.55\pm0.05$ & $0.07\pm0.07$ & 0.45 & 0.40 & $1.41+0.35v$ & 0.60--1.97 \\
\bottomrule
\end{tabular*}
\end{table*}

Each stride is labeled by gait from its foot-contact sequence and aggregated into a gait template (Table~\ref{tab:templates}). Every template specifies the mean touchdown phases relative to the front-left foot, the stance duty factors, a linear stride-frequency law $f_g(v)=a_g+b_g v$, and the speed range in which the dogs used that gait, which bounds the commanded speeds. These templates supply the reference targets for command generation and gait rewards below.

\subsection{Skill policy with a Fourier latent command}\label{sec:method-skill}

An FLD encoder with $n_c=4$ channels encodes the retargeted motion clips. A stride clock and a learned command generator then map user commands into latent commands executed by the skill policy.

\emph{Stride clock and command generator.}\label{sec:method-command} A free-running stride clock advances at the stride frequency $f_g(v_x)$ of the commanded gait (Table~\ref{tab:templates}),
\begin{equation}
  \psi_{t+1}=\big(\psi_t+f_g(v_x)\,\Delta t\big)\bmod 1 .
  \label{eq:clock}
\end{equation}
The clock runs continuously without resets or contact triggers. A multilayer perceptron $M$ maps the commanded gait, velocity, and clock phase to a latent command $\bm{\ell}^\ast_t=(\bm{\phi}^\ast_t,\bm{f}^\ast_t,\bm{\alpha}^\ast_t,\bm{\beta}^\ast_t)$,
\begin{equation}
  \bm{\ell}^\ast_t=M\big(g,\,v_x,\,\omega_z,\,\sin 2\pi\psi_t,\,\cos 2\pi\psi_t\big).
  \label{eq:command-generator}
\end{equation}
We train $M$ via regression on the retargeted dataset, predicting the FLD encoding of the window ending at each frame from that frame's gait label, velocity, and stride phase. Consequently, the phases and frequencies in $\bm{\ell}^\ast_t$ depend strictly on the user command and the gait-specific stride clock.

\emph{Skill policy.} The skill policy $\pi_{\mathrm{skill}}$ takes base linear velocity, proprioception, and the latent command as input and outputs joint position targets. Trained with PPO on flat ground, it tracks the reference clip corresponding to the latent command under rewards for joint positions, base velocities, body orientation, and foot contacts. So that the skill policy accepts generated commands at deployment, half of the training episodes supply the FLD encoding of the reference clip while the other half supply the output of the command generator. Once trained, the skill policy is frozen. It accurately reproduces the limb trajectories and postures of the dogs on flat ground, but cannot adapt them to complex terrain (Fig.~\ref{fig:teaser}a).

\subsection{Shape-invariant phase representation}\label{sec:method-phasemap}

Monitoring and rewarding gait preservation on terrain requires a representation that reads gait identity accurately even as terrain reshapes limb kinematics. Whole-body latent phases lack this invariance.

\emph{Shape coupling in whole-body phases.}\label{sec:diag-entangle} Locally, any latent channel of a whole-body encoder behaves as a weighted sum of body signals oscillating at a common frequency $\omega$ with amplitudes $a_i$ and phases $\theta_i$. The resulting sinusoid,
\begin{equation}
  \begin{aligned}
  z(t)&=\textstyle\sum_i w_i a_i \sin(\omega t+\theta_i)=R\sin(\omega t+\phi_z),\\
  R\,e^{\mathrm{j}\phi_z}&=\textstyle\sum_i w_i a_i\, e^{\mathrm{j}\theta_i},
  \end{aligned}
  \label{eq:mixture}
\end{equation}
has a phase $\phi_z$ that varies with the component amplitudes $a_i$. For example, combining a 0.3\,rad hip oscillation at $0^\circ$ with a 0.4\,rad knee oscillation at $90^\circ$ yields a channel phase that shifts by 0.03 cycles when the knee amplitude rises to 0.6\,rad during a higher step, even with identical joint timing. Reading gait from whole-body latent phases therefore confounds terrain-induced shape changes with gait changes (Section~\ref{sec:res-repr}).

\emph{Per-part phase map.} To eliminate this coupling, we give each body part its own phase, with $p\in\mathcal{P}=\{\text{FL},\text{FR},\text{RL},\text{RR},\text{torso}\}$. Each part is represented by a scalar signal $z_p$, obtained by projecting the body-frame foot position for each leg, or the torso height, orientation, and velocities for the torso, onto its principal oscillation axis. Over a causal window of $H=51$ samples (1.02\,s) ending at the current timestep, each signal is fitted with two harmonics of a shared fundamental frequency $f_0$,
\begin{equation}
  z_p(\tau)\approx B_p+\sum_{n=1}^{2}A_p^{(n)}\sin\!\big(2\pi n f_0\tau+2\pi\phi_p^{(n)}\big),\ \ p\in\mathcal{P},
  \label{eq:two-harmonic}
\end{equation}
where $\tau\le0$ is the time relative to the present and phases are measured in cycles. The second harmonic captures swing--stance asymmetry. Because a uniform time shift adds an identical offset to every fundamental phase, the relative phases
\begin{equation}
  \Delta\phi_{pq}=\wrap\!\big(\phi_q^{(1)}-\phi_p^{(1)}\big),
  \label{eq:relative-phase}
\end{equation}
wrapped to $[-0.5,0.5)$, are invariant to window alignment. Furthermore, because each $z_p$ tracks a single body part, scaling its amplitude or shifting its offset leaves the fitted phase virtually unchanged, making the relative phases invariant to motion shape. We term this analytic construction the \emph{per-part phase map} (Fig.~\ref{fig:overview}b). Apart from the fixed projection axes, it has no learned parameters and uses strictly causal windows, enabling online evaluation during policy training. Extraction details and visualizations on dog and robot motion appear in Section~\ref{supp:sec:phasemap} of the supplementary material.

\emph{Gait identity and motion shape in the phase map.}\label{sec:diag-spec} Although motion-capture strides are labeled using foot-contact timing~\citep{hildebrand1965symmetrical}, the per-part phase map operates purely on kinematics without contact measurements. To verify which phase-map features distinguish the three gaits, we evaluate pairwise relative fundamental phases, second-harmonic phases, amplitudes, offsets, and stride frequency. For each feature $k$, we regress out linear speed dependence within each gait to obtain $\tilde z_k$ and compute the between-to-within-gait variance ratio,
\begin{equation}
  I_k=\frac{\operatorname{Var}_g\!\big(\mathbb{E}[\tilde z_k\mid g]\big)}{\mathbb{E}_g\!\big[\operatorname{Var}(\tilde z_k\mid g)\big]},
  \label{eq:discriminability}
\end{equation}
using circular statistics for phase quantities (Fig.~\ref{fig:diagnosis}b). The gaits differ most in the hind--fore phase relations, with $I=1.6$ and $I=1.7$ for the two same-side leg pairs and $I=1.3$ for diagonal pairs, more than six times larger than any other feature. Specifically, each hind leg lags the fore leg of the same side by 0.73, 0.87, and 0.54 cycles in walk, pace, and trot, respectively (Fig.~\ref{fig:overview}b). The two fore legs, like the two hind legs, move in antiphase across all three gaits ($I<0.01$), while amplitudes, offsets, and second-harmonic phases vary little across gaits ($I\le0.21$). The per-part phase map thus recovers the classical gait taxonomy from limb kinematics alone. Accordingly, we define the gait identity $\bm{\psi}^\ast_g$ by the template inter-limb phase relations, distinguished primarily by hind--fore lag, together with the stride-frequency law $f_g(v)$, while amplitudes and offsets define the motion shape.

\subsection{Gait-preserving terrain policy}\label{sec:method-adapt}

The terrain policy $\pi_{\mathrm{terr}}$ adapts the frozen skill policy's motion shape to complex terrain while keeping gait identity outside its action space. It is trained via PPO on the terrain curriculum described in Section~\ref{sec:impl-training}.

\emph{Action space.} The action $\bm{a}_t=(\Delta\bm{\alpha}_t,\Delta\bm{\beta}_t,\bm{r}_t)$ comprises amplitude and offset modulations $\Delta\bm{\alpha}_t,\Delta\bm{\beta}_t\in[-2,2]^{n_c}$ and a joint residual $\bm{r}_t\in[-2,2]^{12}$. Modulations apply only to the shape components of the generated latent command, while phases and frequencies pass unchanged,
\begin{equation}
  \tilde{\bm{\ell}}_t=\big(\bm{\phi}^\ast_t,\ \bm{f}^\ast_t,\ \bm{\alpha}^\ast_t+\Delta\bm{\alpha}_t,\ \bm{\beta}^\ast_t+\Delta\bm{\beta}_t\big).
  \label{eq:modulated-command}
\end{equation}
The resulting joint position targets are
\begin{equation}
  \bm{q}^{\mathrm{des}}_t=\bm{q}_0+\kappa\big(\pi_{\mathrm{skill}}(\bm{o}_t,\tilde{\bm{\ell}}_t)+\bm{r}_t\big),\qquad \kappa=0.25\,\text{rad},
  \label{eq:joint-target}
\end{equation}
where $\bm{q}_0$ denotes the nominal standing pose. Bounding the residual to $\pm0.5$\,rad per joint ensures that terrain adaptation works through the skill policy.

\emph{Observation space.} During training, the terrain policy acts as a privileged teacher observing proprioception, base linear velocity, the user command, clock phase, generated latent command, previous action, a $17\times11$ local height scan, and privileged simulation parameters (friction coefficient, added payload mass, center-of-mass offset, last push, and foot contacts).

\emph{Structural separation of identity and shape.} Excluding latent phases and frequencies from the terrain policy's action space enforces gait identity structurally. The shape dependence described in Section~\ref{sec:method-phasemap} concerns inferring gait identity from executed motion and does not arise on the command side, where the frozen skill policy has already learned to translate the generated phases $\bm{\phi}^\ast_t$ and frequencies $\bm{f}^\ast_t$ into the inter-limb timing of the commanded gait. Holding these inputs fixed ensures that the skill policy consistently targets the commanded timing, channeling all terrain adaptation through latent amplitude and offset modulation and bounded joint residuals. Because latent modulation acts through the skill policy, the adapted trajectories stay within the motions that the skill policy has learned from the dog data, and the joint residual supplies only what the skill policy cannot express.

\emph{Rewards.}\label{sec:method-reward} The terrain policy maximizes the sum of velocity-tracking rewards, two complementary gait rewards, and standard regularization terms (supplementary material, Table~\ref{supp:tab:rewards}). Because the joint residual can still perturb executed timing, the gait rewards align the final robot motion with the commanded identity. First, the contact-template reward compares measured foot contacts $c_l$ against the contact schedule of the dogs. Given template touchdown phase $\psi^{\mathrm{td}}_{g,l}$ and duty factor $D_{g,l}$, the target contact state of leg $l$ is $c^\ast_l(\psi)=\mathds{1}\big[(\psi-\psi^{\mathrm{td}}_{g,l})\bmod 1<D_{g,l}\big]$, and the reward is the fraction of legs whose contact matches this target,
\begin{equation}
  r_{\mathrm{contact}}=\frac{1}{4}\sum_{l}\mathds{1}\big[c_l=c^\ast_l(\psi)\ \lor\ \delta_l(\psi)<0.06\big],
  \label{eq:contact-reward}
\end{equation}
where $\delta_l(\psi)$ is the cycle distance to the nearest target touchdown or liftoff, providing a tolerance band around contact transitions. Second, the phase-relation reward applies the per-part phase map to the preceding $H$ frames of robot motion and matches the same-side hind--fore phase lags to the template,
\begin{equation}
  r_{\mathrm{phase}}=m_t\exp\!\Big(-\frac{1}{2\sigma^2}\sum_{\mathclap{s\in\{\mathrm{L},\mathrm{R}\}}}\wrap\!\big(\Delta\phi_s-\Delta\psi^\ast_{g,s}\big)^2\Big),
  \label{eq:rhythm-reward}
\end{equation}
where $\Delta\phi_{\mathrm{L}}=\phi^{(1)}_{\mathrm{RL}}-\phi^{(1)}_{\mathrm{FL}}$, $\Delta\phi_{\mathrm{R}}=\phi^{(1)}_{\mathrm{RR}}-\phi^{(1)}_{\mathrm{FR}}$, $\Delta\psi^\ast_{g,s}$ are the corresponding template lags, and $\sigma=0.06$ cycles. The gating factor $m_t$ equals 1 when every leg oscillates above 20\% of its typical gait amplitude and the harmonic fit residual stays within the range of the dog data, and 0.2 otherwise. These two rewards play complementary roles. Specifically, $r_{\mathrm{contact}}$ anchors foot touchdown timing to the clock, while $r_{\mathrm{phase}}$ regulates continuous hind--fore limb coordination throughout both stance and swing independently of the clock.

\subsection{Distillation for deployment}\label{sec:method-deploy}

Together, the skill policy and the terrain policy form the teacher controller, which receives the same privileged information as the baselines and is the controller evaluated in Section~\ref{sec:results}. Because base linear velocity, height scans, and physical parameters are unavailable on hardware, we distill both policies into a student controller that uses proprioception only, in three stages following privileged learning~\citep{lee2020learning,kumar2021rma} (Fig.~\ref{fig:overview}d). First, DAgger~\citep{ross2011dagger} distills the skill policy into a student skill policy $\pi^{S}_{\mathrm{skill}}$ observing a 0.4\,s proprioceptive history and the latent command. Second, following standard hierarchical control practice~\citep{bohez2022imitate}, we retrain the terrain policy on top of the frozen student skill policy using the procedure in Section~\ref{sec:method-adapt} so that high-level commands match the student low-level dynamics. We refer to the student skill policy together with the retrained terrain policy as the \emph{retrained teacher}. Third, the retrained terrain policy is distilled into a student terrain policy $\pi^{S}_{\mathrm{terr}}$ that encodes 1\,s of proprioceptive history via a 1D convolutional network~\citep{kumar2021rma}, predicts base velocity as an auxiliary output~\citep{ji2022concurrent}, and outputs the same action without height scans or privileged inputs. At deployment, the robot executes only the stride clock, the command generator, and the two student policies, and it receives no information about the terrain ahead. The per-part phase map and the gait rewards are used only during training. Policy inputs and distillation hyperparameters are detailed in Section~\ref{supp:sec:settings} of the supplementary material.

%% file: sec/07_experimental_design.tex
\section{Experimental setup}\label{sec:design}

Our experiments investigate six questions. First, does the per-part phase map read gait identity independently of motion shape compared with whole-body latent codes (Q1)? Second, does PRISM preserve the commanded gait on complex terrain while matching the traversal reliability of existing motion priors (Q2)? Third, does preserving the gait yield the energetic, load, and rhythmic benefits observed in animals (Q3)? Fourth, which components of PRISM drive these gains (Q4)? Fifth, does gait preservation generalize to unseen conditions and dynamic disturbances (Q5)? Finally, is the commanded gait retained by the student controller and on the real robot (Q6)?

\input{sec/06_implementation}

\subsection{Evaluation protocol}\label{sec:design-protocol}

Evaluation spans eight terrain types, namely ascending and descending smooth slopes, rough slopes, ascending and descending stairs, discrete blocks, continuous rough ground, and flat ground. For each gait, we command three zero-yaw forward speeds within the speed range of the dogs. The walk is commanded at 0.45, 0.67, and 0.89\,m/s, the pace at 0.55, 0.74, and 0.93\,m/s, and the trot at 0.94, 1.28, and 1.50\,m/s. Each combination of gait, speed, terrain type, and difficulty level is evaluated across 50 robots for 12\,s. Unless noted otherwise, results are reported at difficulty level 6 and averaged over all eight terrain types. Two additional benchmarks supplement this protocol, consisting of a difficulty sweep across levels 0 to 8 and a corridor transition from flat ground up a four-step flight onto a plateau.

\subsection{Baselines}\label{sec:design-baselines}

We benchmark PRISM against five baselines spanning the three controller families discussed in Section~\ref{sec:intro} plus a prior-free controller. \textbf{MPR}~\citep{zhang2025mpr} is the closest hierarchical motion prior, where a high-level policy outputs complete FLD latent commands (phases, frequencies, amplitudes, and offsets) along with joint residuals. Starting from a Go2 reproduction of MPR on its original goal-reaching task, we replace the goal objective with velocity tracking and pair its high-level policy with the same frozen skill policy used by PRISM, so that the two methods differ only in the high-level action space and rewards. \textbf{LatentMimic}~\citep{wang2026latentmimic} rewards minimizing the divergence between the robot and reference latent distributions under a variational motion encoder, progressing from flat-ground style imitation to terrain adaptation. The style stage of our re-implementation reproduces all three gaits on flat ground with tracking errors below those reported in the original paper (supplementary material, Section~\ref{supp:sec:baselines}). \textbf{Conditional AMP}, following Liu et~al.~\citep{liu2025skill}, combines a gait-conditioned adversarial motion prior~\citep{peng2021amp} with the same contact-template reward used in PRISM. \textbf{CPG-dog} implements a rhythm generator in the spirit of CPG-RL and AllGaits~\citep{bellegarda2022cpgrl,bellegarda2024allgaits}, where coupled oscillators run at the phase offsets of the dog templates and an RL policy modulates the oscillators and adds joint residuals. \textbf{B0} is trained with the task reward and the regularizers only. All methods share identical gait and velocity commands, terrains, curriculum, domain randomization, task rewards, regularizers, privileged teacher observations (including the height scan), and training budgets, so that all methods are compared with the information available to the teacher controller. MPR retains its original $\pm0.25$\,rad residual bound, as expanding it to PRISM's $\pm0.5$\,rad bound lowers MPR's gait match further (supplementary material, Section~\ref{supp:sec:baselines}).

\subsection{Metrics}\label{sec:design-metrics}

To evaluate PRISM independently of its training signal, all metrics are computed from foot contacts and IMU measurements and never from the per-part phase map that PRISM uses as a reward. The \emph{success rate} is the fraction of trials in which the robot avoids falling and covers at least 70\% of the commanded distance. \emph{Gait match} is the fraction of strides in which all four foot touchdown phases fall within $\pm0.125$ cycles of the commanded gait template~\citep{hildebrand1965symmetrical}. \emph{TF$_{\text{phase}}$} measures the fraction of stride time during which touchdown phases remain within 0.08 cycles of the template. \emph{JointSuccess} is the fraction of trials that both succeed and achieve a TF$_{\text{phase}}$ of at least 0.8, directly linking terrain traversal with gait adherence. The strides of the dogs themselves attain a gait match of 0.88 and a TF$_{\text{phase}}$ of 0.90, which serve as references. We additionally report the cost of transport, defined as total mechanical work $\sum_t\sum_j|\tau_j\dot q_j|\Delta t$ over all joints $j$ normalized by robot weight and distance traveled, along with the deviations of stride frequency and duty factors from those of the dogs, peak joint torque, and per-leg kinematic similarity to the dogs. All statistics report mean and standard deviation across training seeds (five for PRISM, three for each baseline), with pairwise comparisons assessed via Welch's $t$-test with Holm correction. Per-gait, per-speed, and per-seed breakdowns appear in Section~\ref{supp:sec:results} of the supplementary material.

%% file: sec/06_implementation.tex
\subsection{Training setup}\label{sec:impl-training}\label{sec:impl}

All policies are trained in Isaac Gym~\citep{makoviychuk2021isaac} across 4096 parallel environments. We adopt the ten-level procedural terrain curriculum of Rudin et~al.~\citep{rudin2022parallel}, covering smooth slopes, rough slopes, ascending stairs, descending stairs, discrete blocks, and continuous rough ground. At difficulty level $L\in\{0,\dots,9\}$, stair risers measure $5+10L/9$\,cm, and all other terrain types scale proportionally. Robots advance or regress across levels according to the distance covered per episode. Commands are resampled every 8\,s, with forward speeds drawn from the speed range of each gait in the dog data (Table~\ref{tab:templates}). To support sim-to-real transfer, we apply physical domain randomization, random action delays, and periodic external pushes. The skill policy trains for 4000 iterations, and each terrain policy, including all baselines and ablations, trains for 6000 iterations, requiring 3.1 to 4.2 hours on a single NVIDIA RTX~4090 GPU. Following MPR~\citep{zhang2025mpr}, the FLD encoder uses $n_c=4$ channels over a 31-frame window. Complete training settings appear in Section~\ref{supp:sec:settings} of the supplementary material.

%% file: sec/08_results.tex
\section{Simulation results}\label{sec:results}

\input{sec/08a_representation}

\subsection{Gait preservation on complex terrain (Q2)}\label{sec:res-main}

\begin{table*}[!t]
\caption{Performance comparison at difficulty level 6, averaged across all eight terrain types (mean $\pm$ standard deviation over seeds). The last two columns measure per-leg kinematic similarity to the dogs via foot-path error and joint-trajectory correlation. $^{\ast}$Fraction of dog motion windows with TF$_{\text{phase}}$ of at least 0.8.}
\label{tab:main}
\small
\begin{tabular*}{\linewidth}{@{\extracolsep{\fill}}lcccccc@{}}
\toprule
 & & & & & Foot path & Joint \\
Method & Success $\uparrow$ & Gait match $\uparrow$ & TF$_{\text{phase}}$ $\uparrow$ & JointSuccess $\uparrow$ & error (cm) $\downarrow$ & correlation $\uparrow$ \\
\midrule
Dogs (reference) & -- & 0.88 & 0.90 & 0.80$^{\ast}$ & -- & -- \\
\midrule
B0 (no prior) & 0.822 $\pm$ 0.129 & 0.005 $\pm$ 0.005 & 0.00 $\pm$ 0.00 & 0.00 $\pm$ 0.00 & 4.9 & 0.20 \\
CPG-dog & 0.550 $\pm$ 0.033 & 0.001 $\pm$ 0.001 & 0.00 $\pm$ 0.00 & 0.00 $\pm$ 0.00 & 4.6 & 0.21 \\
MPR~\citep{zhang2025mpr} & 0.996 $\pm$ 0.002 & 0.104 $\pm$ 0.067 & 0.08 $\pm$ 0.05 & 0.00 $\pm$ 0.00 & 3.8 & 0.56 \\
LatentMimic~\citep{wang2026latentmimic} & 0.999 $\pm$ 0.001 & 0.344 $\pm$ 0.006 & 0.39 $\pm$ 0.00 & 0.20 $\pm$ 0.01 & 2.8 & 0.46 \\
Conditional AMP~\citep{liu2025skill} & 1.000 $\pm$ 0.000 & 0.340 $\pm$ 0.030 & 0.34 $\pm$ 0.03 & 0.16 $\pm$ 0.03 & 2.8 & 0.57 \\
\textbf{PRISM} & 0.987 $\pm$ 0.011 & \textbf{0.829 $\pm$ 0.035} & \textbf{0.88 $\pm$ 0.02} & \textbf{0.75 $\pm$ 0.05} & \textbf{2.3} & \textbf{0.63} \\
\bottomrule
\end{tabular*}
\end{table*}

PRISM builds on a skill policy that accurately reproduces all three gaits of the dogs on flat ground, tracking reference joint trajectories with a mean absolute error of 0.09 to 0.14\,rad (supplementary material, Section~\ref{supp:sec:skill}). The gaits carried onto terrain thus originate directly from the animal demonstrations.

\emph{Comparison with baselines.} Table~\ref{tab:main} summarizes all methods at difficulty level 6. PRISM and the three data-driven motion priors (MPR, LatentMimic, and conditional AMP) all achieve high traversal reliability, with success rates between 0.99 and 1.00. They diverge sharply, however, in gait preservation. PRISM achieves a gait match of 0.83, approaching the 0.88 that the strides of the dogs themselves reach, whereas LatentMimic and conditional AMP reach 0.34 and MPR reaches 0.10. PRISM also achieves a JointSuccess of 0.75, meaning that in 75\% of trials it both traverses the terrain and maintains the commanded gait for at least 80\% of stride time, more than three times the rate of LatentMimic (20\%) and conditional AMP (16\%). The continuous TF$_{\text{phase}}$ metric yields the same ranking, and PRISM outperforms every baseline in both gait match and JointSuccess with statistical significance (all Holm-corrected $p<0.001$).

\begin{figure}[!t]
\centering
\begin{tikzpicture}
\begin{axis}[prismfig, ybar=0.4pt, width=\columnwidth, height=5.0cm, bar width=3.3pt,
    ymin=0, ymax=1.08, ylabel={Gait match},
    symbolic x coords={T1,T2,T3,T4,T5,T6,T7,T8}, xtick=data,
    xticklabels={Flat,Slope\\up,Slope\\down,Rough\\slope,Rough,Blocks,Stairs\\up,Stairs\\down},
    xticklabel style={align=center, font=\scriptsize}, enlarge x limits=0.08, area legend,
    legend style={at={(0.5,1.03)}, anchor=south, legend columns=4, font=\scriptsize, /tikz/every even column/.append style={column sep=3pt}},
    error bars/y dir=both, error bars/y explicit, error bars/error bar style={black!65, line width=0.4pt}, error bars/error mark options={black!65, rotate=90, mark size=1.2pt}]
\addplot[fill=cPRISM, draw=none] coordinates {(T1,0.969) +- (0,0.045) (T2,0.887) +- (0,0.054) (T3,0.921) +- (0,0.030) (T4,0.880) +- (0,0.042) (T5,0.902) +- (0,0.041) (T6,0.861) +- (0,0.070) (T7,0.645) +- (0,0.030) (T8,0.572) +- (0,0.069)};
\addplot[fill=cAMP, draw=none] coordinates {(T1,0.538) +- (0,0.078) (T2,0.378) +- (0,0.028) (T3,0.425) +- (0,0.052) (T4,0.325) +- (0,0.034) (T5,0.441) +- (0,0.032) (T6,0.430) +- (0,0.077) (T7,0.082) +- (0,0.008) (T8,0.105) +- (0,0.014)};
\addplot[fill=cLM, draw=none] coordinates {(T1,0.360) +- (0,0.010) (T2,0.365) +- (0,0.018) (T3,0.383) +- (0,0.018) (T4,0.379) +- (0,0.007) (T5,0.376) +- (0,0.008) (T6,0.350) +- (0,0.010) (T7,0.276) +- (0,0.005) (T8,0.264) +- (0,0.008)};
\addplot[fill=cMPR, draw=none] coordinates {(T1,0.082) +- (0,0.081) (T2,0.097) +- (0,0.074) (T3,0.113) +- (0,0.092) (T4,0.109) +- (0,0.073) (T5,0.070) +- (0,0.058) (T6,0.089) +- (0,0.048) (T7,0.139) +- (0,0.075) (T8,0.132) +- (0,0.060)};
\draw[dashed, black!50] (rel axis cs:0,0.8148) -- (rel axis cs:1,0.8148);
\node[anchor=south east, font=\scriptsize, text=black!55] at (rel axis cs:1,0.8148) {dogs};
\legend{PRISM, Cond.\ AMP, LatentMimic, MPR}
\end{axis}
\end{tikzpicture}
\caption{Gait match across terrain types at difficulty level 6. Error bars denote standard deviations across seeds, and the dashed line marks the gait match of the dogs.}
\label{fig:terrain}
\end{figure}

\emph{Breakdown by terrain and gait.} PRISM leads on all eight terrain types by at least 0.31 in gait match and exceeds 0.86 on slopes, rough ground, and discrete blocks (Fig.~\ref{fig:terrain}). Stairs require the largest adjustments in motion shape and produce the widest separation between methods. PRISM retains a gait match of 0.65 on ascending stairs and 0.57 on descending stairs, whereas conditional AMP drops from 0.54 on flat ground to 0.08 and 0.11, and LatentMimic drops to 0.28 and 0.26. Averaged over the three gaits, PRISM keeps more than twice the gait match of every baseline on stairs, 0.61 against at most 0.27. PRISM also leads for every gait. Averaged over all terrain types, it matches the walk command in 90\% of strides, the pace command in 70\%, and the trot command in 89\%, whereas no baseline exceeds 32\%, 30\%, and 75\%, respectively. For walk and trot, PRISM even reaches a higher gait match than the strides of the dogs themselves (supplementary material, Section~\ref{supp:sec:results}).

\emph{Failure modes of baselines.} The baselines lose the commanded gait through distinct mechanisms. Because MPR allows its high-level policy to modify all latent parameters, including phases and frequencies, it collapses to nearly the same gait regardless of command across all three seeds. On level-6 stairs and blocks, its first-seed mean touchdown phases (FR, RL, RR) under walk, pace, and trot commands are $(0.52, 0.99, 0.45)$, $(0.54, 0.98, 0.47)$, and $(0.51, 0.96, 0.44)$, all clustered near the pace template $(0.50, 0.95, 0.44)$, matching the mode collapse noted by its authors~\citep{zhang2025mpr}. LatentMimic exhibits a similar drift toward $(0.50, 0.62, 0.18)$ across all commands, between the trot and walk templates, because matching a marginal latent distribution leaves the policy unconstrained in selecting which gait mode to execute~\citep{wang2026latentmimic}. Conditional AMP receives the same contact-template reward as PRISM yet loses the gait where the terrain demands the largest change of shape, reflecting the rigidity of whole-motion imitation. Finally, B0 and CPG-dog produce none of the gaits of the dogs, with CPG-dog also recording the lowest traversal success, demonstrating that a hand-structured rhythm generator fitted to the same data falls short of a learned skill policy.

\begin{figure*}[!t]
\centering
\includegraphics[width=\textwidth]{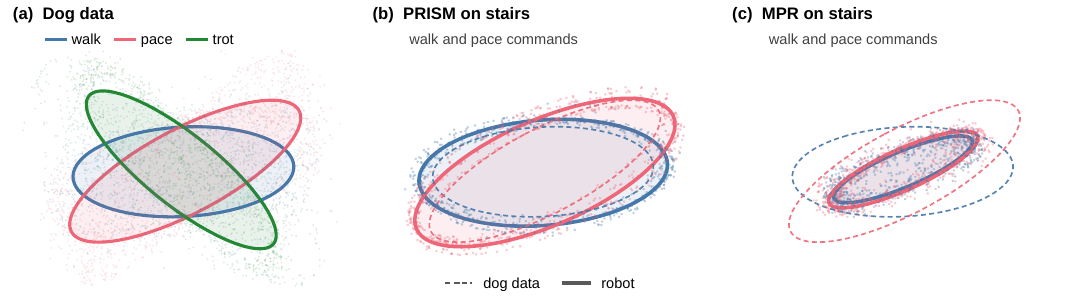}
\caption{Gaits in the phase manifold. For each motion window, the fundamental phase and amplitude of the four legs define a point projected via 3D PCA fitted to the dog data. Over one stride, the point traces a ring whose plane orientation encodes inter-limb phase relations. (a) Dog data. (b) PRISM and (c) MPR climbing the corridor steps under walk and pace commands, with the rings of the dog data shown dashed. Lines are the rings of the mean phase relations and amplitudes, dots denote individual windows, and discs indicate ring planes.}
\label{fig:rings}
\end{figure*}

\emph{Gaits in the phase manifold.} Gait preservation and collapse can also be visualized geometrically in a phase manifold, following periodic autoencoder analyses~\citep{starke2022deepphase}. Constructing this manifold from our contact-free per-part phase map (Section~\ref{sec:method-phasemap}), we map each window's fundamental leg phases $\phi_p^{(1)}$ and amplitudes $A_p^{(1)}$ to an eight-dimensional vector
\begin{equation}
  \bm{u}=\big(A_p^{(1)}\cos 2\pi\phi_p^{(1)},\;A_p^{(1)}\sin 2\pi\phi_p^{(1)}\big)_{p\in\{\text{FL},\text{FR},\text{RL},\text{RR}\}}.
  \label{eq:ring}
\end{equation}
Over a stride, all four phases advance together by one cycle at fixed relative offsets, tracing a closed ring. Ring radius reflects leg amplitudes, whereas ring orientation, meaning the plane in which the ring lies, is determined primarily by the inter-limb phase relations~\eqref{eq:relative-phase}, with only minor sensitivity to amplitude ratios. Uniformly scaling leg amplitudes alters ring radius while preserving orientation, whereas switching gaits rotates the ring plane. We measure gait separation by the largest principal angle between ring planes in $\mathbb{R}^8$. The walk and pace planes of the dog data lie 24$^\circ$ apart, walk and trot 40$^\circ$ apart, and pace and trot 64$^\circ$ apart (Fig.~\ref{fig:rings}a). Walk and pace are therefore the hardest pair to keep apart. On the corridor steps (Fig.~\ref{fig:rings}b, c), PRISM maintains each ring close to the plane of its gait in the dog data, within 5$^\circ$ for walk and 7$^\circ$ for pace, keeping the two gaits 18$^\circ$ apart. Under MPR, both commands collapse onto virtually identical planes just 3$^\circ$ apart near pace, with ring radii reduced by roughly one third relative to the dog data. PRISM carries two distinct gaits of the dogs onto stairs, while MPR merges both commands into a single gait.

\begin{figure*}[!t]
\centering
\begin{tikzpicture}
\begin{axis}[prismfig, width=0.46\textwidth, height=4.6cm, clip=false,
    xmin=0.45, xmax=4.55, ymin=-0.04, ymax=1.04, ytick={0,0.5,1},
    xtick={1,2,3,4}, xticklabels={PRISM, Cond.\ AMP, LatentMimic, MPR}, xtick style={draw=none},
    ylabel={Gait match}, xlabel={Style parameter of each method, from weak to strong},
    title={(a)}, title style={at={(0,1)}, anchor=south west, font=\scriptsize\bfseries, inner sep=1.5pt},
    every axis plot/.append style={line width=0.7pt}]
\draw[black!12] (axis cs:1.5,-0.04) -- (axis cs:1.5,1.04) (axis cs:2.5,-0.04) -- (axis cs:2.5,1.04) (axis cs:3.5,-0.04) -- (axis cs:3.5,1.04);
\draw[dashed, black!50] (axis cs:0.45,0.88) -- (axis cs:4.55,0.88);
\node[anchor=south east, font=\scriptsize, text=black!55, inner sep=2pt] at (axis cs:4.55,0.88) {dogs};
\addplot[cPRISM, mark=none] coordinates {(0.73,0.647) (0.91,0.676) (1.09,0.829) (1.27,0.892)};
\addplot[cAMP, mark=none] coordinates {(1.82,0.010) (2.00,0.340) (2.18,0.334)};
\addplot[cLM, mark=none] coordinates {(2.73,0.313) (2.91,0.344) (3.09,0.332) (3.27,0.325)};
\addplot[cMPR, mark=none] coordinates {(3.73,0.183) (3.91,0.104) (4.09,0.220) (4.27,0.018)};
\addplot[only marks, mark=*, mark size=1.9pt, cPRISM] coordinates {(0.73,0.647) (0.91,0.676)};
\addplot[only marks, mark=*, mark size=1.9pt, cAMP] coordinates {(1.82,0.010)};
\addplot[only marks, mark=*, mark size=1.9pt, cLM] coordinates {(2.73,0.313) (3.09,0.332) (3.27,0.325)};
\addplot[only marks, mark=*, mark size=1.9pt, cMPR] coordinates {(3.73,0.183) (4.09,0.220)};
\addplot[only marks, mark=*, mark size=1.9pt, mark options={draw=cPRISM, fill=white}] coordinates {(1.27,0.892)};
\addplot[only marks, mark=*, mark size=1.9pt, mark options={draw=cAMP, fill=white}] coordinates {(2.18,0.334)};
\addplot[only marks, mark=*, mark size=1.9pt, mark options={draw=cMPR, fill=white}] coordinates {(4.27,0.018)};
\addplot[only marks, mark=*, mark size=2.8pt, mark options={draw=black, fill=cPRISM, line width=0.7pt}] coordinates {(1.09,0.829)};
\addplot[only marks, mark=*, mark size=2.8pt, mark options={draw=black, fill=cAMP, line width=0.7pt}] coordinates {(2.00,0.340)};
\addplot[only marks, mark=*, mark size=2.8pt, mark options={draw=black, fill=cLM, line width=0.7pt}] coordinates {(2.91,0.344)};
\addplot[only marks, mark=*, mark size=2.8pt, mark options={draw=black, fill=cMPR, line width=0.7pt}] coordinates {(3.91,0.104)};
\begin{scope}[font=\scriptsize, text=black!80]
\draw[black, fill=black!40, line width=0.7pt] (axis cs:1.92,0.745) circle (2.8pt);
\node[anchor=west, inner sep=0pt] at (axis cs:2.08,0.745) {standard setting};
\fill[black!40] (axis cs:1.92,0.635) circle (1.9pt);
\node[anchor=west, inner sep=0pt] at (axis cs:2.08,0.635) {success rate of at least 0.97};
\draw[black!55, fill=white, line width=0.7pt] (axis cs:1.92,0.525) circle (1.9pt);
\node[anchor=west, inner sep=0pt] at (axis cs:2.08,0.525) {success rate below 0.97};
\end{scope}
\end{axis}
\end{tikzpicture}\hfill
\begin{tikzpicture}
\begin{axis}[prismfig, width=0.42\textwidth, height=4.6cm, clip=false, xmin=-0.4, xmax=8.4, xtick={0,1,...,8},
    ylabel={Gait match}, xlabel={Difficulty level}, ymin=-0.04, ymax=1.04, ytick={0,0.5,1},
    title={(b)}, title style={at={(0,1)}, anchor=south west, font=\scriptsize\bfseries, inner sep=1.5pt},
    every axis plot/.append style={line width=0.8pt, mark size=1.4pt}]
\draw[dashed, black!50] (axis cs:-0.4,0.88) -- (axis cs:8.4,0.88);
\addplot[color=cPRISM, mark=*] coordinates {(0,0.971) (1,0.962) (2,0.949) (3,0.931) (4,0.914) (5,0.885) (6,0.881) (7,0.867) (8,0.833)};
\addplot[color=cPRISM!55, mark=*, mark options={fill=white}] coordinates {(0,0.879) (1,0.856) (2,0.827) (3,0.802) (4,0.782) (5,0.739) (6,0.733) (7,0.717) (8,0.665)};
\addplot[color=cAMP, mark=diamond*] coordinates {(0,0.493) (1,0.479) (2,0.465) (3,0.442) (4,0.420) (5,0.373) (6,0.373) (7,0.363) (8,0.354)};
\addplot[color=cLM, mark=triangle*] coordinates {(0,0.364) (1,0.359) (2,0.354) (3,0.350) (4,0.354) (5,0.340) (6,0.347) (7,0.334) (8,0.330)};
\addplot[color=cMPR, mark=square*] coordinates {(0,0.108) (1,0.110) (2,0.122) (3,0.125) (4,0.123) (5,0.133) (6,0.132) (7,0.136) (8,0.135)};
\begin{scope}[font=\scriptsize, anchor=west, inner sep=0pt]
\node[text=black!55] at (axis cs:8.6,0.985) {dogs};
\node[text=cPRISM] at (axis cs:8.6,0.845) {PRISM};
\node[text=cPRISM!70] at (axis cs:8.6,0.665) {PRISM student};
\node[text=cAMP] at (axis cs:8.6,0.405) {Cond.\ AMP};
\node[text=cLM] at (axis cs:8.6,0.300) {LatentMimic};
\node[text=cMPR!85!black] at (axis cs:8.6,0.135) {MPR};
\end{scope}
\draw[black!50, line width=0.3pt] (axis cs:8.42,0.885) -- (axis cs:8.58,0.97);
\end{axis}
\end{tikzpicture}
\caption{(a) Gait match at level 6 across sweeps of each method's style parameter, with the standard setting matching Table~\ref{tab:main}. (b) Gait match across terrain difficulty levels 0 to 8. Dashed lines denote the gait match of the dogs.}
\label{fig:pareto}\label{fig:difficulty}
\end{figure*}

\emph{Sensitivity to the style parameter.} To test whether alternative hyperparameter choices alter the comparison, Fig.~\ref{fig:pareto}a sweeps the primary style weight of each method, namely the gait-reward weight in PRISM, the residual penalty in MPR, the imitation weight in LatentMimic, and the style weight in conditional AMP. Across all configurations attaining a success rate of at least 0.97, PRISM achieves gait matches from 0.65 to 0.83. Even its weakest setting surpasses the best configuration of every baseline, which peaks at 0.34 for LatentMimic and conditional AMP and 0.22 for MPR. PRISM's advantage holds consistently across the full parameter range (supplementary material, Section~\ref{supp:sec:results}).

\emph{Terrain difficulty.} Across difficulty levels 0 to 8, PRISM maintains a gait match between 0.83 and 0.97, exceeding the strongest baseline by at least 0.47 at every level while keeping traversal success above 0.95 alongside the other motion priors (Fig.~\ref{fig:pareto}b). At the easiest level, the gait match of the baselines is already at most 0.49, so the baselines lose the gait even on mild terrain. The student controller, which uses proprioception only, achieves a gait match of 0.67 to 0.88 across all levels, outperforming every privileged baseline despite lacking terrain perception. On a sustained eight-step staircase with 15\,cm risers, the maximum step height in the training curriculum, PRISM reaches the upper landing in 99.6\% of trials, as reliably as the baseline motion priors, and preserves the commanded gait in 53\% of flight strides, more than twice the highest baseline rate (supplementary material, Section~\ref{supp:sec:results}).

\begin{figure*}[!t]
\centering
\includegraphics[width=\textwidth]{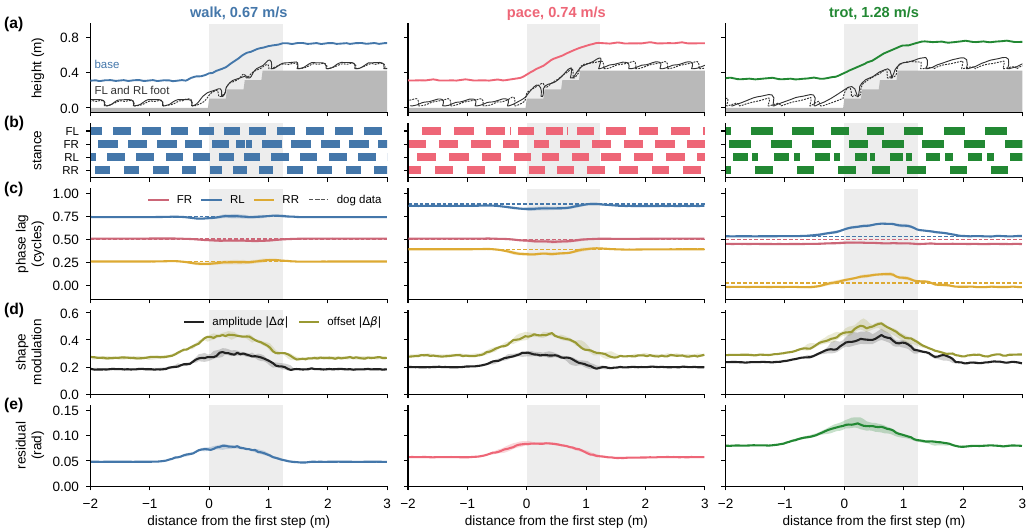}
\caption{Motion shape adapts on stairs while gait identity stays fixed. PRISM-controlled robots traverse four steps (shaded) under a constant command. (a) Side view of one robot showing base height and front-left (solid) and rear-left (dashed) foot paths. (b) Four-leg footfall stance diagram. (c) Inter-limb phase lags relative to the front-left leg, with the values of the dog data dashed. (d) Latent amplitude and offset modulations. (e) Joint residual. Curves and shaded bands show mean $\pm$ standard deviation in (c) and median with interquartile range in (d, e) across 32 robots.}
\label{fig:corridor}
\end{figure*}

\emph{Transitions onto and off stairs.} Fig.~\ref{fig:corridor} illustrates how the terrain policy responds as the robot transitions from flat ground across four steps onto a plateau. On the stairs, latent amplitude modulation increases by 20\% to 45\%, offset modulation by 26\% to 40\%, and joint residuals by 23\% to 31\%, depending on the gait. The feet lift over the risers (Fig.~\ref{fig:corridor}a), and all three adaptation signals settle back to their flat-ground values once on the plateau. By contrast, inter-limb phase lags deviate from the dog data by an average of only 0.02 cycles in walk, 0.03 in pace, and 0.06 in trot. These shifts are far smaller than the 0.17 to 0.40 cycle inter-gait spacing, so each footfall sequence continues unbroken (Fig.~\ref{fig:corridor}b, c). The terrain is thus met by a change of the motion shape, and the gait identity stays in place. Touchdown phase error on the stairs confirms this advantage quantitatively. Averaged across all three gaits, PRISM incurs a phase error of 0.06 cycles, compared with 0.12 for LatentMimic, 0.19 for MPR, 0.23 for conditional AMP, and 0.29 for B0. PRISM is the only controller whose error stays below 0.10 cycles across every gait.

\subsection{Benefits of the preserved gait (Q3)}\label{sec:res-benefit}

Animals select and maintain gaits to economize energy, limit limb loads, and sustain a regular locomotor rhythm~\citep{hoyt1981energetics,farley1991mechanical}. We examine whether PRISM confers these same advantages on stairs, the terrain demanding the largest kinematic adaptation (Table~\ref{tab:quality}).

\begin{table}[!t]
\caption{Rhythm fidelity, peak joint torque, and cost of transport on level-6 stairs (means across seeds). Freq.\ and Duty denote deviations in stride frequency and duty factor from the dog templates, CoT is the cost of transport, and Rise is its percentage increase from flat ground to stairs.}
\label{tab:quality}
\footnotesize\setlength{\tabcolsep}{2.5pt}
\begin{tabular*}{\linewidth}{@{\extracolsep{\fill}}lccccc@{}}
\toprule
 & Freq. & Duty & Peak torque & CoT & Rise \\
Method & (\%)\,$\downarrow$ & $\downarrow$ & (N\,m)\,$\downarrow$ & $\downarrow$ & (\%)\,$\downarrow$ \\
\midrule
B0 (no prior) & 89.2 & 0.135 & 33.8 & 1.24 & 60.5 \\
CPG-dog & 40.6 & 0.161 & 35.3 & 1.85 & 84.1 \\
MPR & 55.3 & 0.131 & 35.6 & 1.00 & 29.8 \\
LatentMimic & 12.9 & 0.117 & 34.2 & 0.78 & 17.7 \\
Conditional AMP & 46.2 & 0.119 & 34.8 & 0.90 & 47.7 \\
\textbf{PRISM} & \textbf{1.3} & \textbf{0.092} & \textbf{33.5} & \textbf{0.77} & \textbf{14.3} \\
\bottomrule
\end{tabular*}
\end{table}

\emph{Stride rhythm.} Measured directly from foot contacts on stairs, PRISM's stride frequency deviates from the speed law of the dogs by only 1.3\%, compared with 13\% to 89\% across baselines, and its duty factors likewise stay closest to the dog templates. Both rhythm errors are significantly lower than those of all three motion priors after Holm correction ($p<0.05$). This rhythmic accuracy depends on more than the stride clock alone, as conditional AMP receives the identical clock and contact-template reward yet deviates by 46\% in stride frequency.

\emph{Energy cost and joint loads.} On stairs, PRISM achieves a cost of transport of 0.77, matching LatentMimic and reducing energy expenditure by 14\% to 58\% relative to the other baselines. Its cost of transport rises by only 14\% from flat ground to stairs, the smallest terrain penalty of any method. Conditional AMP and MPR, which lose the commanded gait most severely on stairs, incur the steepest energy penalties among the motion priors. This relation also holds across individual runs. For each terrain type, gait, and speed, we paired motion-prior runs that keep the commanded gait in at least 80\% of strides with runs that keep it in less than 20\%. Over the 59 conditions in which both kinds of runs occur, the gait-preserving runs consume 7\% less energy ($p<0.001$, Wilcoxon signed-rank test) and 20\% less under walk. PRISM also records the lowest peak joint torque across all methods, whereas MPR saturates the 35.55\,N\,m knee torque limit in every stair condition.

\emph{Kinematic similarity to the dogs.} Although PRISM explicitly constrains only gait identity, its adapted leg kinematics stay close to the animal demonstrations. Averaged over individual leg cycles, PRISM exhibits a 2.3\,cm foot-path error and a 0.63 joint-trajectory correlation with the dogs (Table~\ref{tab:main}), outperforming every baseline despite having no joint-tracking reward during terrain training. Modulating amplitudes and offsets through the frozen skill policy confines terrain adaptation to the motions learned from the dogs.

\subsection{Contribution of each component (Q4)}\label{sec:res-ablation}

\begin{table}[!t]
\caption{Ablation and distillation study at difficulty level 6. Each ablation removes one component of PRISM, and the final two rows track performance across the distillation pipeline (Section~\ref{sec:method-deploy}). JS denotes JointSuccess.}
\label{tab:ablation}\label{tab:chain}
\footnotesize\setlength{\tabcolsep}{3pt}
\begin{tabular*}{\linewidth}{@{\extracolsep{\fill}}lcc@{}}
\toprule
Variant & Gait match & JS \\
\midrule
PRISM, full (teacher controller) & \textbf{0.83} & \textbf{0.75} \\
\midrule
Without fixed gait identity & 0.49 & 0.30 \\
Without shape modulation & 0.80 & 0.67 \\
Without gait rewards & 0.56 & 0.35 \\
\quad without phase-relation reward & 0.71 & 0.60 \\
\quad without contact-template reward & 0.66 & 0.70 \\
Without Fourier interface & 0.59 & 0.44 \\
Free latent command, no gait reward & 0.06 & 0.00 \\
\midrule
Retrained teacher & 0.73 & 0.50 \\
Student controller (proprioception only) & 0.73 & 0.52 \\
\bottomrule
\end{tabular*}
\end{table}

Table~\ref{tab:ablation} evaluates the effect of removing each PRISM component individually. Every ablated variant retaining the skill policy with a locked or rewarded gait attains a traversal success rate of at least 0.98, isolating gait preservation as the differentiating factor.

\emph{Fixed gait identity.} Allowing the terrain policy to adjust phase offsets and stride frequency, with the bounds and rewards of the probe of Section~\ref{sec:res-repr}, drops gait match from 0.83 to 0.49 and JointSuccess from 0.75 to 0.30. This added freedom brings no gain in traversal success and leads the policy to abandon the commanded gait. Releasing the entire latent command with no gait rewards, mirroring MPR's high-level policy, collapses gait match further to 0.06. Structurally locking gait identity is therefore the primary driver of gait preservation.

\emph{Shape modulation.} Removing latent amplitude and offset modulation forces the terrain policy to adapt solely through joint residuals, lowering gait match to 0.80 and JointSuccess to 0.67. Enabling shape modulation reduces joint residual magnitudes by 22\% across level-6 terrains and by 24\% on stairs, shifting part of the terrain adaptation, such as higher foot clearance and pitch adjustment, into the skill policy trained on the dog data.

\emph{Gait rewards.} Removing both gait rewards yields a gait match of 0.56. Including only the contact-template reward raises this to 0.71, while including only the phase-relation reward yields 0.66. Combining both achieves 0.83 gait match and the highest JointSuccess (0.75), confirming their complementary roles.

\emph{Fourier interface.} Replacing the FLD latent command with a one-hot gait indicator trained identically lowers gait match to 0.59 and JointSuccess to 0.44. The Fourier parameterization is essential both for continuous latent shape modulation and for defining phase-relation rewards.

\begin{figure*}[!t]
\centering
\includegraphics[width=0.85\textwidth]{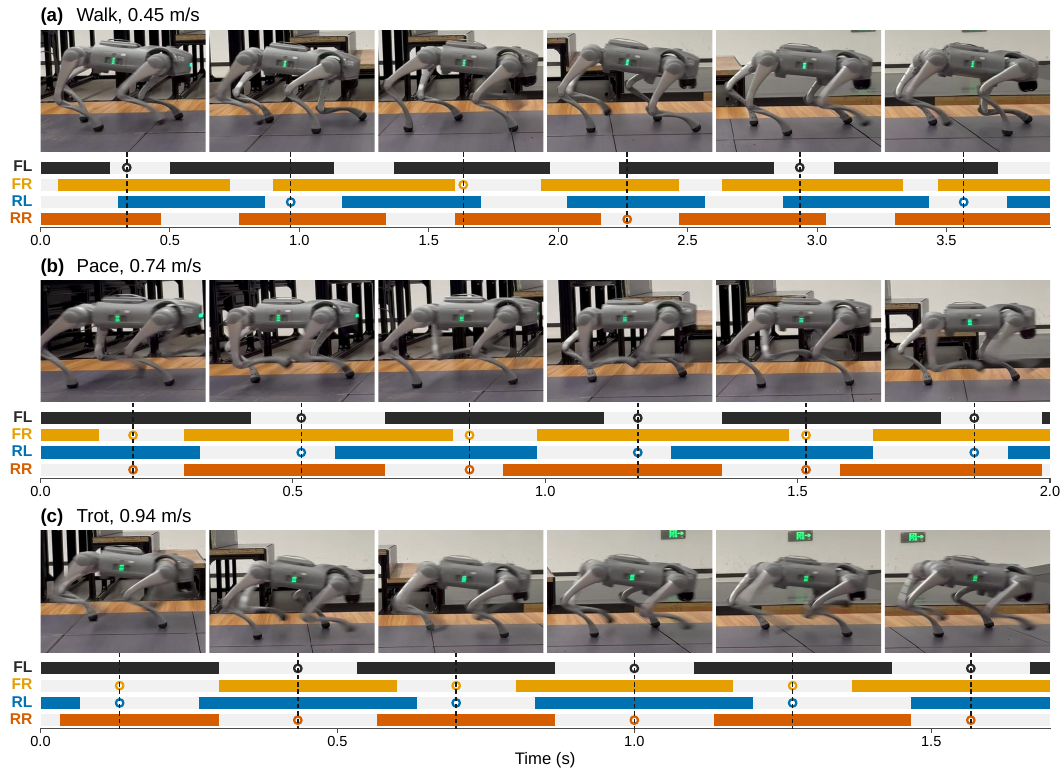}
\caption{Real-world gaits executed on flat ground. For each gait, video snapshots are aligned above the corresponding instants in the four-leg stance diagram extracted from the same recording, with circles marking feet in swing.}
\label{fig:real}
\end{figure*}

\subsection{Generalization and robustness (Q5)}\label{sec:res-general}

\begin{table}[!t]
\caption{Gait match under out-of-distribution conditions. Dynamic disturbances are tested at difficulty level 3, and unseen speeds lie outside the training command range.}
\label{tab:general}
\footnotesize\setlength{\tabcolsep}{3pt}
\begin{tabular*}{\linewidth}{@{\extracolsep{\fill}}lccc@{}}
\toprule
Condition & PRISM & PRISM student & MPR \\
\midrule
Nominal & \textbf{0.93} & 0.80 & 0.12 \\
Friction coefficient 0.3 & \textbf{0.93} & 0.80 & 0.12 \\
Payload of 3\,kg & \textbf{0.93} & 0.80 & 0.13 \\
Action delay of 20\,ms & 0.78 & \textbf{0.82} & 0.11 \\
Unseen speeds & \textbf{0.68} & -- & 0.16 \\
\bottomrule
\end{tabular*}
\end{table}

\emph{Held-out combinations and unseen speeds.} We retrained PRISM after holding out two gait--terrain pairs, pace on stairs and trot on blocks, and evaluated it on these unseen pairs. PRISM succeeds in 99.8\% of trials and preserves the commanded gait in 51\% of strides, 1.8 times the rate of conditional AMP (29\%) and nearly twice that of LatentMimic (26\%), although both baselines were trained directly on those pairs. At commanded speeds outside the training range, PRISM maintains a 0.68 gait match, four times that of MPR (Table~\ref{tab:general}).

\emph{Dynamic disturbances.} Reducing ground friction to 0.3 or adding a 3\,kg payload leaves the gait match of both PRISM controllers unchanged, and a 20\,ms action delay still yields gait matches of 0.78 and 0.82. Traversal success remains at or above 0.94 across all perturbations, with both PRISM controllers maintaining six to eight times the gait match of MPR. Structural phase locking thus preserves gaits under changes in the dynamics of the robot as well as changes in terrain geometry.

\begin{table*}[!t]
\caption{Inter-limb phases and stride frequency on the real Unitree Go2 on flat ground. Phases are measured relative to the front-left foot (mean $\pm$ standard deviation across strides). In tolerance counts strides whose three phases all fall within 0.125 cycles of the mean of the dogs, and the stride frequency of the dogs follows $f_g(v)$ from Table~\ref{tab:templates} at the commanded speed.}
\label{tab:realonboard}
\small
\begin{tabular*}{\linewidth}{@{\extracolsep{\fill}}llcccccc@{}}
\toprule
 & & \multicolumn{3}{c}{Inter-limb phase (cycles)} & In tolerance & \multicolumn{2}{c}{Stride frequency (Hz)} \\
\cmidrule(lr){3-5}\cmidrule(lr){7-8}
Gait & Source & FR & RL & RR & (strides) & Robot & Dogs \\
\midrule
Walk & Dogs & $0.501\pm0.055$ & $0.737\pm0.129$ & $0.243\pm0.134$ & & & \\
 & Robot, 0.45\,m/s & $0.526\pm0.004$ & $0.734\pm0.008$ & $0.246\pm0.006$ & 34 of 34 & 1.17 & 1.17 \\
 & Robot, 0.67\,m/s & $0.520\pm0.009$ & $0.744\pm0.011$ & $0.251\pm0.010$ & 48 of 48 & 1.37 & 1.36 \\
 & Robot, 0.89\,m/s & $0.513\pm0.013$ & $0.727\pm0.014$ & $0.233\pm0.013$ & 65 of 65 & 1.56 & 1.56 \\
\midrule
Pace & Dogs & $0.499\pm0.036$ & $0.900\pm0.089$ & $0.396\pm0.089$ & & & \\
 & Robot, 0.55\,m/s & $0.536\pm0.005$ & $0.825\pm0.006$ & $0.342\pm0.009$ & 53 of 53 & 1.23 & 1.24 \\
 & Robot, 0.74\,m/s & $0.522\pm0.018$ & $0.845\pm0.022$ & $0.331\pm0.020$ & 56 of 57 & 1.38 & 1.37 \\
\midrule
Trot & Dogs & $0.498\pm0.066$ & $0.499\pm0.078$ & $0.001\pm0.090$ & & & \\
 & Robot, 0.94\,m/s & $0.476\pm0.008$ & $0.543\pm0.006$ & $0.014\pm0.012$ & 40 of 40 & 1.74 & 1.74 \\
 & Robot, 1.28\,m/s & $0.471\pm0.006$ & $0.575\pm0.010$ & $0.011\pm0.008$ & 28 of 28 & 1.88 & 1.86 \\
\bottomrule
\end{tabular*}
\end{table*}

\begin{figure*}[!t]
\centering
\includegraphics[width=0.88\textwidth]{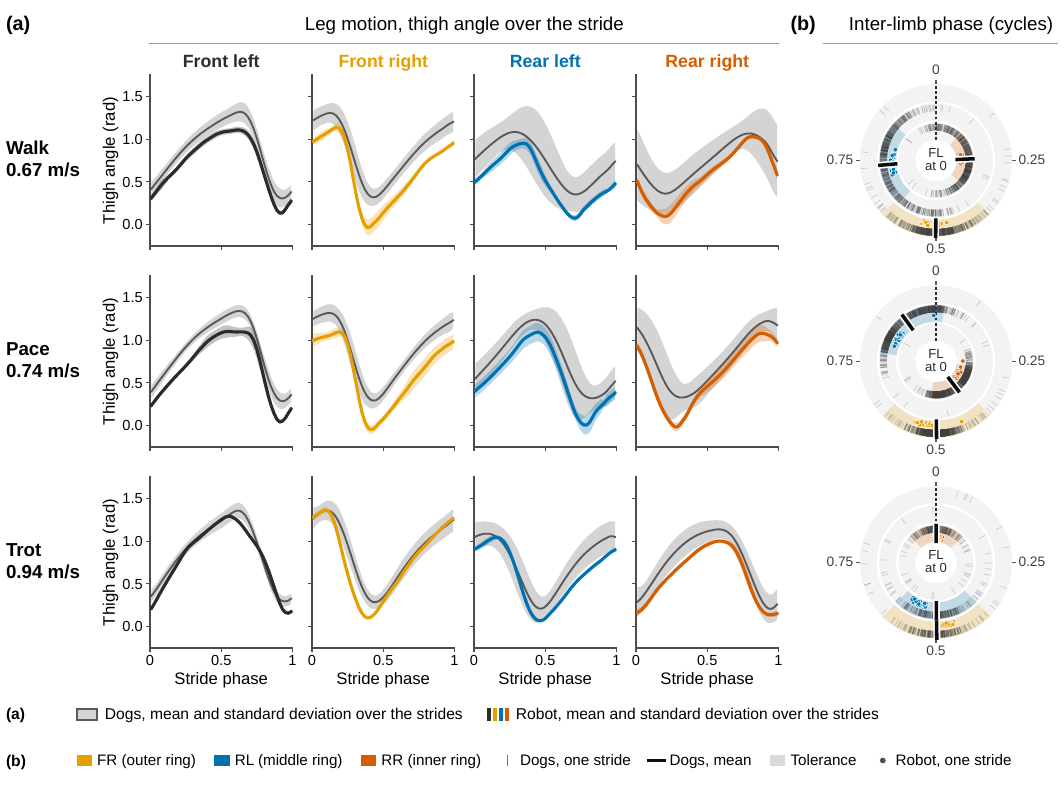}
\caption{Leg kinematics and inter-limb coordination of the real robot match those of the dogs on flat ground. (a) Thigh joint angles of all four legs over one stride at a representative speed per gait. (b) Inter-limb phases relative to the front-left leg, read like a clock and pooled across all commanded speeds of the gait. The outer half of each ring plots the strides of the dogs, with their mean shown as a black line and the $\pm0.125$-cycle tolerance as a shaded arc, while the inner half plots the strides of the robot.}
\label{fig:realonboard}
\end{figure*}

\subsection{Distillation to proprioception (Q6)}\label{sec:res-deploy}

The final rows of Table~\ref{tab:ablation} track gait preservation across the distillation pipeline. The commanded gait is retained along the whole chain, with a gait match of 0.83 for the teacher controller and 0.73 for both the retrained teacher and the student controller. Removing the height scan and all privileged inputs in the final distillation stage leaves the gait match unchanged. Even without exteroception, the student controller more than doubles the gait match (0.73 against 0.34) and JointSuccess (0.52 against 0.20) of the strongest privileged baseline. Because gait identity is enforced structurally inside the controller, removing terrain perception leaves the commanded gait intact. Relying solely on proprioception, the student controller traverses level-6 terrains, including stairs and blocks, in 91\% of trials.

%% file: sec/08a_representation.tex
\subsection{Separation of gait identity and motion shape (Q1)}\label{sec:res-repr}\label{sec:diag}

We first evaluate how cleanly the per-part phase map separates gait identity from motion shape on held-out dog recordings and simulated robot rollouts.

\begin{table}[!t]
\caption{Mean absolute shift of relative phases (cycles) under timing-preserving shape augmentations on held-out dog test windows.}
\label{tab:invariance}
\footnotesize\setlength{\tabcolsep}{2.5pt}
\begin{tabular*}{\linewidth}{@{\extracolsep{\fill}}lcccc@{}}
\toprule
Representation & Foot lift & Stride length & Body height & Pitch/roll \\
\midrule
Per-part (PRISM) & \textbf{0.0016} & \textbf{0.0004} & \textbf{0.0000} & \textbf{0.0022} \\
FLD, $n_c=4$ & 0.0205 & 0.0059 & 0.0180 & 0.0357 \\
FLD, $n_c=8$ & 0.0280 & 0.0068 & 0.0277 & 0.0356 \\
\bottomrule
\end{tabular*}
\end{table}

\emph{Invariance to shape augmentations.}\label{sec:diag-invariance} We applied four timing-preserving shape augmentations to held-out dog test windows, altering foot lift, stride length, body height, and body pitch or roll. Because footfall timing remains identical under all four perturbations, an ideal gait-identity code should stay invariant. Table~\ref{tab:invariance} compares the relative phases~\eqref{eq:relative-phase} of the per-part phase map against relative channel phases from whole-body FLD encoders~\citep{li2024fld} with $n_c=4$ channels (the setup used in MPR and our skill policy) and $n_c=8$ channels. Per-part phases shift by at most 0.0022 cycles, which is 13 to 16 times smaller than the shifts observed in the $n_c=4$ FLD encoder under foot-lift, stride-length, and body-orientation changes. Doubling the number of FLD channels leaves this sensitivity unchanged, showing that the shape coupling stems from whole-body encoding and persists at higher capacity.

\begin{figure*}[!t]
\centering
\includegraphics[width=\textwidth]{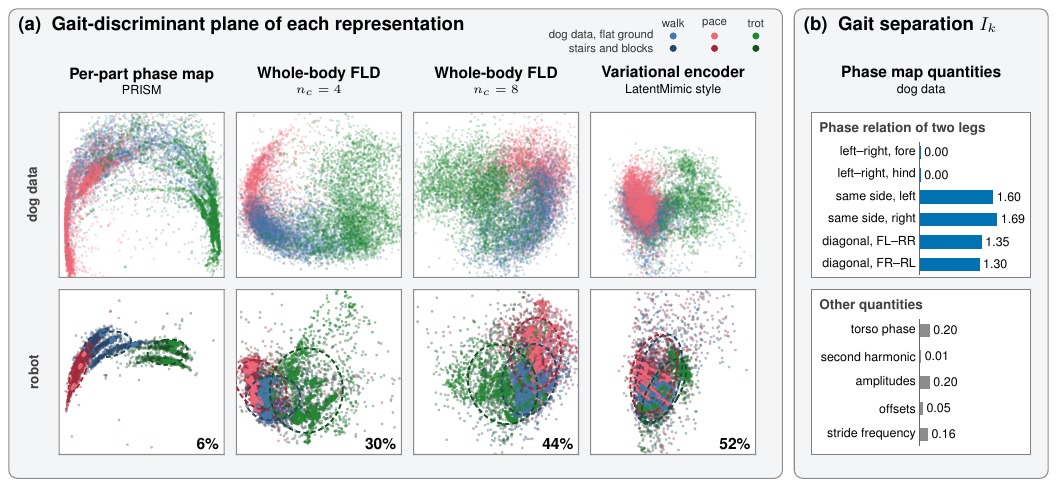}
\caption{Per-part phase codes separate gait identity from motion shape. (a) Dog windows (top) and gait-correct robot windows on flat ground (light) and on stairs and blocks (dark, bottom), projected onto the two gait-discriminant directions of each representation. Ellipses indicate 1.5 standard deviations, and percentages report the fraction of stairs-and-blocks windows misassigned to another gait. (b) Gait discriminability across phase-map quantities on dog data, quantified by the between-to-within-gait variance ratio $I_k$.}
\label{fig:diagnosis}
\end{figure*}

\emph{Terrain-induced misclassification.}\label{sec:diag-misclass} Next, we encoded robot rollouts on complex terrain from a policy whose gait timing is fixed by a contact clock, retaining only windows whose footfall contacts match the commanded gait. We classified each window using a nearest-centroid classifier across the per-part phase map, both whole-body FLD encoders, and a variational encoder in the style of LatentMimic~\citep{wang2026latentmimic}. Because every retained window exhibits the correct footfall timing, any misclassification on stairs and blocks reflects terrain-induced shape variation being conflated with a gait change. Using centroids computed from flat-ground robot motion, the per-part phase map misclassifies only 6\% of windows on stairs and blocks, at least five times fewer than whole-body FLD codes (30\% to 44\%) and the variational encoder (52\%) (Fig.~\ref{fig:diagnosis}a). Using centroids from the dog templates raises error rates across all representations while preserving the same ranking (supplementary material, Section~\ref{supp:sec:repr}). In the per-part phase map, the windows of the three gaits form bands that remain clearly separated on stairs and blocks, whereas they overlap in the whole-body and variational spaces.

\emph{Probe with free phase relations.} To test whether traversing complex terrain requires altering gait identity, we trained a variant of the terrain policy permitted to shift every latent phase by up to $\pm0.15$ cycles and scale stride frequency by up to $\pm25\%$ under light regularization. On stairs and blocks, this probe shifted leg phases by a median of only 0.03 cycles relative to flat ground, far below the 0.17 to 0.40 cycle separation between gaits. The terrain can therefore be traversed within the commanded gait identity. Granting this freedom nevertheless degraded gait fidelity, causing the probe to abandon pace even on flat ground, where its gait match dropped to zero compared with 0.66 to 0.88 under fixed phases.

%% file: sec/09_real_world.tex
\section{Real-world experiments}\label{sec:real}

We deploy the distilled PRISM student controller on a Unitree Go2, executing the complete pipeline onboard. The hardware experiments test two questions. First, does the robot accurately reproduce the gaits of the dogs on flat ground? Second, does it preserve the commanded gait while traversing stairs, natural ground, and uneven blocks, also when it carries a payload?

\begin{figure*}[!t]
\centering
\includegraphics[width=\textwidth]{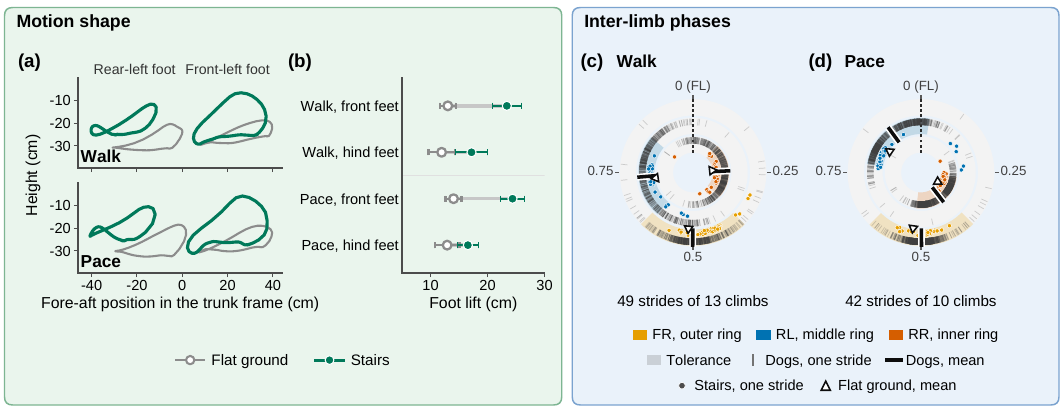}
\caption{On a staircase with 20\,cm risers, PRISM adapts motion shape while preserving the inter-limb phases of walk and pace. (a) Mean side-view paths of the rear-left and front-left feet in the trunk frame over one stride. (b) Vertical foot lift over one stride (mean $\pm$ standard deviation across strides). (c, d) Inter-limb phases on the stair flight plotted on the phase dials of Fig.~\ref{fig:realonboard}b.}
\label{fig:realstairs}
\end{figure*}

\begin{figure*}[!t]
\centering
\includegraphics[width=0.85\textwidth]{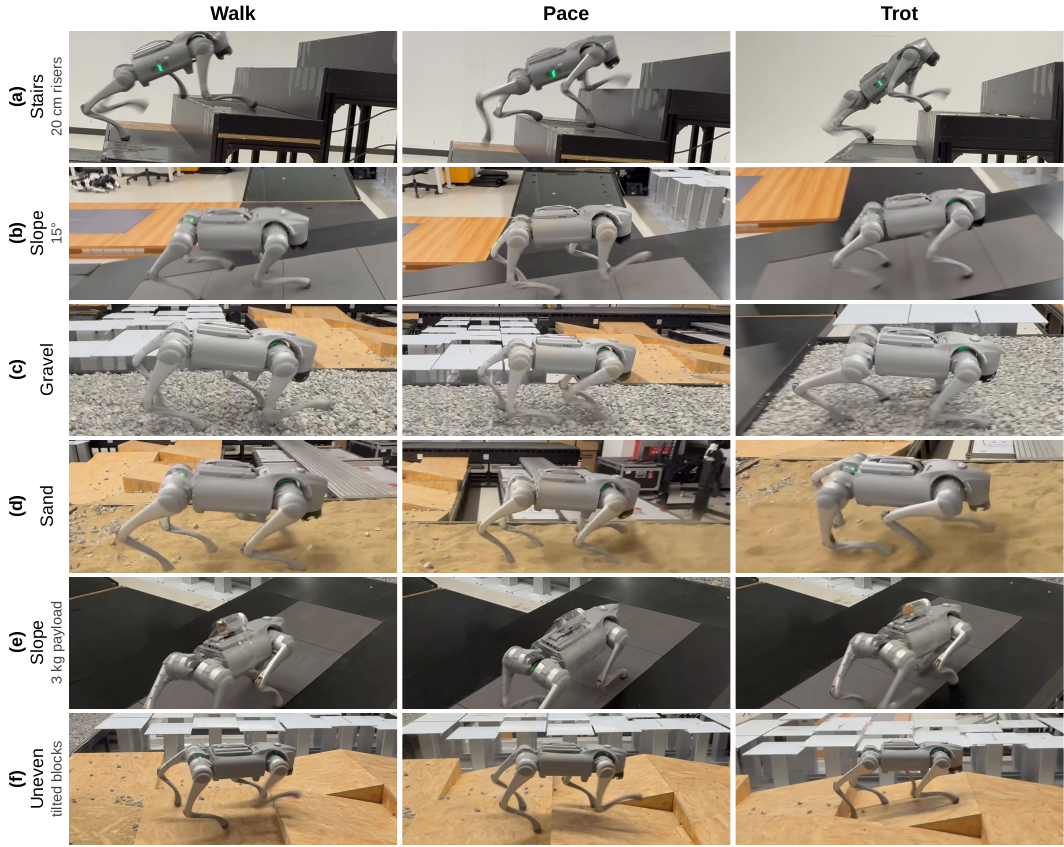}
\caption{Real-world terrain traversal under all three gait commands. (a) Staircase with 20\,cm risers. (b--d) Continuous course combining a 15$^\circ$ slope, loose gravel, and sand. (e) The same slope traversed with a 3\,kg trunk payload. (f) Uneven blocks made of tilted wooden slabs.}
\label{fig:realterrain}
\end{figure*}

\begin{table}[!t]
\caption{Successful real-world trials out of ten attempts per terrain condition and commanded gait.}
\label{tab:realsucc}
\footnotesize\setlength{\tabcolsep}{2.5pt}
\begin{tabular*}{\linewidth}{@{\extracolsep{\fill}}lccc@{}}
\toprule
Condition & Walk & Pace & Trot \\
\midrule
E1 flat ground & 10/10 & 10/10 & 10/10 \\
E2 stairs with 20\,cm risers & 7/10 & 9/10 & 9/10 \\
E3 slope, gravel, and sand & 10/10 & 10/10 & 10/10 \\
E4 course of E3 with 3\,kg payload & 9/10 & 10/10 & 10/10 \\
E5 uneven blocks & 8/10 & 9/10 & 10/10 \\
\bottomrule
\end{tabular*}
\end{table}

\subsection{Setup}\label{sec:real-setup}\label{sec:real-exp}

The stride clock, command generator, and both student policies run at 50\,Hz on the onboard NVIDIA Jetson Orin Nano, sending joint position targets directly to the motor controllers. Sensing consists solely of joint encoders and the onboard IMU, while a human operator specifies gait, forward speed, and yaw rate via remote control. We evaluate five conditions across ten trials per gait. On flat ground (E1), the robot walks at 0.45, 0.67, and 0.89\,m/s, paces at 0.55 and 0.74\,m/s, and trots at 0.94 and 1.28\,m/s. The staircase (E2) comprises an initial 10\,cm step followed by four 20\,cm risers with 40\,cm treads. A continuous course (E3) links a 15$^\circ$ slope, loose gravel, and soft sand in a single uninterrupted run, which is then repeated carrying a 3\,kg trunk payload (E4). Finally, an uneven block field (E5) composed of variably tilted wooden slabs changes foothold inclination from step to step.

\subsection{Results}\label{sec:real-results}

\emph{Footfall patterns on flat ground.} Video-derived footfall diagrams on flat ground confirm the lateral sequence of walk, the same-side pairs of pace, and the diagonal pairs of trot (Fig.~\ref{fig:real}). Mean touchdown phases deviate from the templates of the dogs by 0.03 cycles on average and at most 0.09 cycles, comparable to the variation between the strides of the dogs themselves (Table~\ref{tab:templates}). Every trial lies closer to its commanded gait template than to either alternative gait (supplementary material, Section~\ref{supp:sec:real}).

\emph{Fidelity of leg kinematics and coordination.} The joint encoders extend this analysis across all 325 recorded strides over the seven flat-ground commands, quantifying both per-leg kinematics and inter-limb timing (Fig.~\ref{fig:realonboard} and Table~\ref{tab:realonboard}). Mean thigh-angle trajectories closely track those of the dogs across all four legs and all three gaits, achieving correlation coefficients between 0.95 and 1.00. The limb motion that the skill policy learned from the dogs therefore survives the transfer to the hardware. Inter-limb coordination is quantified by the phase of each foot's fore--aft oscillation relative to the front-left foot, computed identically for the robot and retargeted dog data. Across 324 of the 325 strides, all three inter-limb phases fall within the $\pm0.125$-cycle gait-match tolerance around the dogs, demonstrating consistent single-stride gait fidelity. Mean phases stay within 0.03 cycles of those of the dogs on average, far less than the differences between the gaits, and stride frequency matches the speed law of the dogs within 1.1\% at every command.

\emph{Walk and pace on stairs with 20\,cm risers.} Learned quadruped controllers typically climb stairs using a trot or an unconstrained emergent gait~\citep{lee2020learning,miki2022learning,kumar2021rma,agarwal2023legged}, whereas animal-derived walk and pace gaits have rarely been demonstrated on tall steps. Here we evaluate PRISM on 20\,cm risers reaching nearly half the Go2 leg length. The robot climbs the staircase in 25 of 30 trials across walk, pace, and trot commands (Fig.~\ref{fig:realterrain}a and Table~\ref{tab:realsucc}). To clear the steps, the terrain policy actively reshapes the flat-ground motion of the dogs (Fig.~\ref{fig:realstairs}a, b). The trunk pitches upward to match the stair slope (Fig.~\ref{fig:realterrain}a), while front-foot lift increases to 22 to 24\,cm relative to the trunk, roughly double the flat-ground lift of 10 to 14\,cm and higher than the 20\,cm risers that the flat-ground lift could not clear.

Under this substantial shape adaptation, both walk and pace preserve their gait identity (Fig.~\ref{fig:realstairs}c, d). On the flight, mean inter-limb phases shift from flat ground by at most 0.05 cycles for walk and 0.04 cycles for pace. All three inter-limb phases remain within the tolerance around the dogs in 37 of 49 walk strides and 31 of 42 pace strides, with per-climb mean phases lying within tolerance in 22 of 23 climbs. These hardware trials mirror the simulated corridor results of Fig.~\ref{fig:corridor}, combining substantial motion-shape adaptation with stable gait identity. To the best of our knowledge, this is the first hardware demonstration preserving walk and pace learned from flat-ground animal motion capture on stairs of this height.

\emph{Natural ground, payload, and uneven blocks.} The robot completes the continuous slope, gravel, and sand course in all 30 trials (Fig.~\ref{fig:realterrain}b--d), although gravel and sand yield under the feet and were not modeled in simulation. Carrying the 3\,kg payload, it completes the same course in 29 of 30 trials (Fig.~\ref{fig:realterrain}e), consistent with our simulated payload tests (Table~\ref{tab:general}), and traverses the tilted wooden blocks in 27 of 30 trials (Fig.~\ref{fig:realterrain}f). As shown in the videos on the project page,\footnote{\url{https://prism-locomotion.github.io}} walk, pace, and trot remain visually distinct across every terrain. Across all five conditions, PRISM succeeds in 141 of 150 trials (94\%, Table~\ref{tab:realsucc}).

%% file: sec/10_discussion.tex
\section{Discussion}\label{sec:discussion}

\emph{Selecting which part of the demonstration to preserve.} Motion priors are traditionally tuned by asking how tightly a policy should track the reference demonstration. Our findings highlight a more fundamental question, namely which part of the demonstration should be held invariant. Constraining whole-body motion produces rigidity on complex terrain, whereas leaving a whole-body latent command unconstrained invites gait drift. Adjusting penalty weights alone resolves neither issue, as no hyperparameter setting of any baseline approaches PRISM's gait match (Fig.~\ref{fig:pareto}a). Once the invariant quantities defining the commanded behavior are isolated, here the inter-limb phase relations, locking them structurally allows the rest of the motion to adapt freely. Releasing these phases to the terrain policy drops gait match from 0.83 to 0.49 while success stays at or above 0.98. Likewise, the student controller matches the retrained teacher's gait match after losing height scans and all privileged inputs (Table~\ref{tab:ablation}), confirming that gait preservation is anchored in the controller architecture independently of exteroceptive sensing.

\emph{Relation to latent-space imitation and central pattern generators.}\label{sec:method-relation} The same view places PRISM and existing motion priors in one common framework. Let $Z=(\tau,\gamma)$ denote a deterministic encoding of a motion $X$ into gait identity $\tau$ and motion shape $\gamma$. Applying the chain rule to the Kullback--Leibler divergence between reference and policy motion distributions yields
\begin{equation}
  \begin{aligned}
  D\big(P^{\mathrm{ref}}_X\,\|\,P^{\pi}_X\big)={}&
  \underbrace{D\big(P_\tau\big)}_{\text{identity}}+
  \underbrace{\mathbb{E}_{\tau}D\big(P_{\gamma\mid\tau}\big)}_{\text{shape}}\\
  &+\underbrace{\mathbb{E}_{\tau,\gamma}D\big(P_{X\mid\tau,\gamma}\big)}_{\text{detail}},
  \end{aligned}
  \label{eq:kl-chain}
\end{equation}
where each term compares the reference distribution against the policy. Adversarial motion priors penalize all three terms jointly, LatentMimic~\citep{wang2026latentmimic} penalizes identity and shape together in a single latent term, and a hierarchical prior whose high level may edit the whole latent command can give up all three. PRISM treats each term according to its physical role, anchoring the identity term in the controller architecture, letting the terrain policy adapt the shape term within bounded modulation, and delegating fine kinematic detail to the skill policy. Structurally, PRISM also echoes CPG-based controllers~\citep{bellegarda2022cpgrl,bellegarda2024allgaits}, where an oscillator fixes gait timing while an RL policy modulates amplitudes. Unlike hand-designed CPGs, however, PRISM extracts its fixed timing directly from animal demonstrations and synthesizes limb motions through a skill policy learned from animal kinematics.

%% file: sec/11_conclusion.tex
\section{Conclusion}\label{sec:conclusion}

We presented PRISM, a Fourier motion prior that transfers animal gaits learned from flat-ground motion capture onto complex terrain. PRISM separates gait identity, defined by inter-limb phase relations, from motion shape, anchoring identity within a learned hierarchical controller while letting a terrain policy adapt motion shape. Across eight simulated terrain types, PRISM preserves commanded walk, pace, and trot gaits in 83\% of strides at a 99\% traversal success rate, more than doubling the gait match of the strongest baseline among five competing methods. It also maintains the stride frequencies of the dogs and exhibits the smallest energy increase on stairs of any evaluated controller. Deployed on a Unitree Go2 using only joint encoders and an IMU, the student controller preserves commanded gaits on stairs with 20\,cm risers, a slope, gravel, sand, and uneven blocks. More broadly, these results suggest that effective terrain transfer with motion priors depends primarily on choosing which invariants of a demonstration to preserve, more than on tuning tracking tightness.

Future work will explore integrating a high-level planner that selects gaits, regulates speed, and coordinates smooth gait transitions, alongside exteroceptive elevation mapping~\citep{miki2022learning} so that the student controller can anticipate shape adjustments before contacting a step. Because the per-part phase map requires only gait-labeled motion capture, extending PRISM to asymmetric gaits such as bound and gallop, as well as to other animal species and robot morphologies, represents a natural next step.

%% file: sec/supplementary.tex
This supplementary material provides implementation details, extended tables, and supplementary figures referenced in the main text. Section, figure, and table numbers with the prefix S refer to this supplementary material, and the references are those of the main text. Unless noted otherwise, all metrics follow the main evaluation protocol (Section~\ref{sec:design}), evaluated at difficulty level 6 and averaged across all eight terrain types and training seeds.

\section{Training and evaluation settings}\label{supp:sec:settings}

\emph{Simulation, optimization, and domain randomization.} All policies are trained in Isaac Gym~\citep{makoviychuk2021isaac} using PPO~\citep{schulman2017ppo}. Table~\ref{supp:tab:setup} lists the hyperparameters shared across the terrain policies of PRISM, all baselines, and all ablations.

\begin{table}[H]
\centering
\caption{Settings of the simulation, the PPO optimization of the terrain policies, and the domain randomization.}
\label{supp:tab:setup}
\begin{tabular}{ll@{\hspace{1.2cm}}ll}
\toprule
\multicolumn{2}{l}{\emph{Simulation and optimization (PPO)}} & \multicolumn{2}{l}{\emph{Domain randomization}} \\
\midrule
Parallel robots & 4096 & Friction coefficient & 0.3--1.25 \\
Physics, policy time step & 5\,ms, 20\,ms & Added base mass & $-1$ to $+2$\,kg \\
Joint gains $K_p$, $K_d$ & 20, 0.5 & Center-of-mass offset & $\pm3$\,cm \\
Action scale $\kappa$ & 0.25\,rad & Gains, motor strength & $\pm10\%$ \\
Steps per iteration & 48 & Joint offsets & $\pm0.02$\,rad \\
Epochs, mini-batches & 5, 4 & Pushes & 0.5\,m/s every 8\,s \\
Entropy coefficient & 0.002 & Action delay (teachers) & 0--5\,ms \\
Initial action std. & 0.6 & Action delay (students) & 0--20\,ms \\
Actor and critic layers & 512, 256, 128 (ELU) & & \\
\bottomrule
\end{tabular}
\end{table}

\emph{Terrain curriculum and commands.} The terrain grid spans 10 difficulty levels and 20 columns comprising smooth slopes (15\%), rough slopes (15\%), ascending stairs (20\%), descending stairs (20\%), discrete blocks (15\%), and continuous rough ground (15\%). At normalized difficulty $d=L/9$ for level $L\in\{0,\dots,9\}$, slope gradient is $0.4d$, stair riser height is $5+10d$\,cm with 0.31\,m treads, block height is $5+7d$\,cm, and roughness amplitude is $2+4d$\,cm. Commands are resampled every 8\,s with gait sampling probabilities of 0.35 for walk, 0.30 for pace, 0.30 for trot, and 0.05 for standing. Forward speeds are sampled from the speed range of each gait in the dog data (Table~\ref{tab:templates}) and clipped at 1.5\,m/s. Yaw rates are drawn from $[-1,1]$\,rad/s and zeroed with probability 0.3. Episodes terminate after 20\,s or earlier upon base contact or excessive body tilt.

\emph{Skill policy and command generator.} The FLD encoder~\citep{li2024fld} takes base linear and angular velocities, projected gravity, and joint positions over a 31-frame window. The command generator is a two-hidden-layer MLP with 256 units per layer. The skill policy observes base linear velocity, proprioception (base angular velocity, projected gravity, joint positions, joint velocities, and previous action), and the latent command, represented by the sine and cosine of each channel phase alongside normalized frequency, amplitude, and offset. Skill training episodes initialize from random frames of the reference clips.

\emph{Rewards of the terrain policy.} Table~\ref{supp:tab:rewards} lists all reward terms. The two gait rewards are Eqs.~\eqref{eq:contact-reward} and~\eqref{eq:rhythm-reward}.

\begin{table}[H]
\centering
\caption{Reward terms of the terrain policy. The symbols $\bm{v}^{xy}$ and $\omega_z$ denote the base linear and yaw velocities.}
\label{supp:tab:rewards}
\begin{tabular}{llr}
\toprule
Term & Expression & Weight \\
\midrule
Linear velocity & $\exp(-\|\bm{v}^{xy}-\bm{v}^{xy}_{\mathrm{cmd}}\|^2/0.25)$ & 2.0 \\
Yaw rate & $\exp(-(\omega_z-\omega_{z,\mathrm{cmd}})^2/0.25)$ & 1.0 \\
Contact template & Eq.~\eqref{eq:contact-reward} & 1.0 \\
Phase relation & Eq.~\eqref{eq:rhythm-reward} & 1.0 \\
Shape modulation & $\|\Delta\bm{\alpha}\|^2+\|\Delta\bm{\beta}\|^2$ & $-0.05$ \\
Joint residual & $\|\bm{r}\|^2$ & $-0.1$ \\
Action rate & $\|\bm{q}^{\mathrm{des}}_t-\bm{q}^{\mathrm{des}}_{t-1}\|^2/\kappa^2$ & $-0.005$ \\
Collision & undesired body contacts & $-1.0$ \\
Torque limits & excess over limit & $-0.2$ \\
Torques & $\|\bm{\tau}\|^2$ & $-2\times10^{-5}$ \\
Joint acceleration & $\|\ddot{\bm{q}}\|^2$ & $-2.5\times10^{-7}$ \\
Foot acceleration & $\|\ddot{\bm{p}}_{\mathrm{feet}}\|^2$ & $-10^{-4}$ \\
Foot contact force & excess over 150\,N & $-0.005$ \\
Termination & fall & $-200$ \\
\bottomrule
\end{tabular}
\end{table}

\emph{The four policies and distillation.} Table~\ref{supp:tab:policies} summarizes the four policies in PRISM. The student skill policy is distilled via DAgger~\citep{ross2011dagger} over 1500 iterations of 24 environment steps. Teacher actions are mixed in with a probability that decays linearly to zero over the first 200 iterations, and the dataset aggregates the most recent 8 iterations. The terrain policy is retrained atop the frozen student skill policy under 0 to 20\,ms action delays. The student terrain policy processes 50 frames of proprioception through three 1D convolutional layers (64 channels, kernel sizes 6, 4, and 3, stride 2) to form a 64-dimensional history embedding. It pairs an auxiliary velocity prediction head (loss weight 0.5) with the same actor architecture as the teacher and is distilled over 5000 iterations, with teacher mixing across the first 300 iterations. Skill-policy distillation preserves inter-limb timing accurately, keeping flat-ground gait match within 0.03 of the skill policy across all three gaits.

\begin{table}[H]
\centering
\caption{The four policies of PRISM. The skill policies output the 12 joint position targets, and the terrain policies output the modulation $\Delta\bm{\alpha},\Delta\bm{\beta}$ of the latent command and the joint residual $\bm{r}$. The command comprises the gait, the velocity command, the clock phase, and the generated latent command.}
\label{supp:tab:policies}
\small
\begin{tabular}{>{\raggedright\arraybackslash}p{3.9cm}p{0.9cm}>{\raggedright\arraybackslash}p{6.2cm}>{\raggedright\arraybackslash}p{5.2cm}}
\toprule
Policy & Level & Observations & Training \\
\midrule
Skill policy $\pi_{\mathrm{skill}}$ & Low & proprioception, base linear velocity, latent command & imitation of the motion data by RL on flat ground \\
Terrain policy $\pi_{\mathrm{terr}}$ & High & proprioception, base linear velocity, height scan, privileged state, command & RL on terrain with $\pi_{\mathrm{skill}}$ frozen \\
Student skill policy $\pi^{S}_{\mathrm{skill}}$ & Low & 0.4\,s of proprioception, latent command & distilled from $\pi_{\mathrm{skill}}$ \\
Student terrain policy $\pi^{S}_{\mathrm{terr}}$ & High & 1\,s of proprioception, command & distilled from the terrain policy retrained on $\pi^{S}_{\mathrm{skill}}$ \\
\bottomrule
\end{tabular}
\end{table}

\emph{Evaluation.} The first second of every 12\,s evaluation rollout is discarded. Metrics requiring longer contact histories are computed from 15\,s rollouts across 32 robots per condition. Stride-frequency error is the relative deviation of contact-measured stride frequency from the speed law of the dogs at the commanded gait and speed. Duty-factor error is the mean absolute deviation of each foot's duty factor from the gait template. Peak joint torque is the maximum absolute joint torque per condition, averaged across conditions. Limb-motion similarity compares each leg's single-cycle motion against the mean cycle of the dogs for that gait via foot-path error and joint-trajectory correlation, both independent of inter-limb timing. Corridor phase error is the mean touchdown-phase deviation from the template during stair traversal. Pairwise differences between PRISM and each baseline are evaluated via Welch's $t$-test with Holm correction.

\section{Per-part phase map}\label{supp:sec:phasemap}

\begin{figure}[H]
\centering
\includegraphics[width=\textwidth]{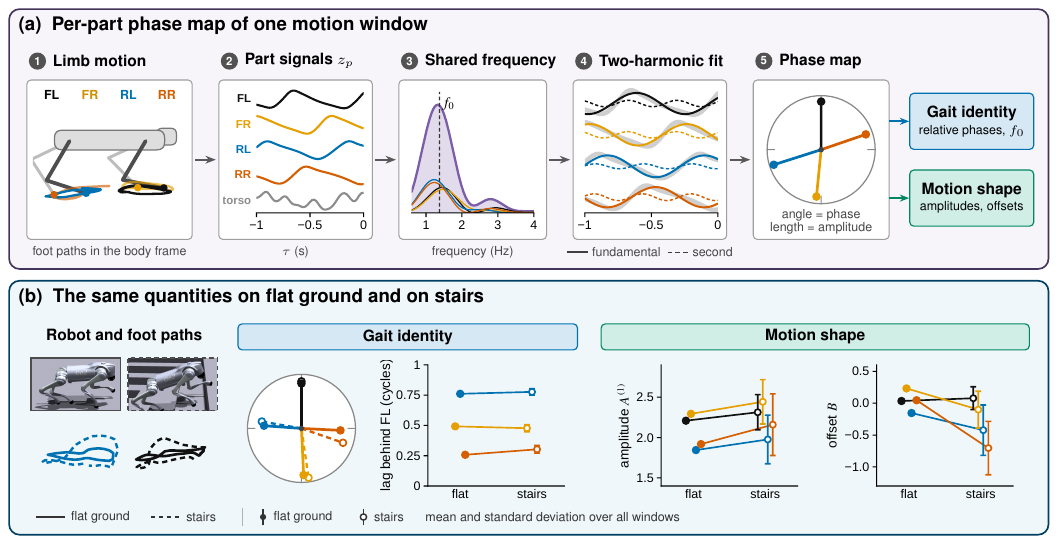}
\caption{Per-part phase map. (a) Extraction steps on a retargeted dog motion window. Body-frame foot positions (step 1) are projected into one scalar signal $z_p$ per leg and one for the torso (step 2). Summing spectral power across the four leg signals identifies a shared fundamental frequency $f_0$, which is refined during harmonic fitting (step 3). Each signal is fitted with fundamental and second harmonics at $f_0$ and $2f_0$ (step 4). Each leg's fundamental component is plotted as a phasor whose angle represents phase relative to the front-left leg and whose length represents amplitude (step 5). (b) Corresponding quantities for a commanded robot walk on flat ground and ascending stairs from the rollouts in Section~\ref{supp:sec:repr}, showing mean and standard deviation across windows.}
\label{supp:fig:phasemap}
\end{figure}

Fig.~\ref{supp:fig:phasemap}a illustrates the extraction pipeline on a dog motion window, and Fig.~\ref{supp:fig:phasemap}b demonstrates its shape invariance on robot rollouts. Between flat ground and ascending stairs, phase lags relative to the front-left leg shift by at most 0.05 cycles under a commanded walk, far smaller than the 0.17 to 0.40 cycle inter-gait spacing. Meanwhile, amplitudes grow by 5\% to 13\% and offsets shift by up to 0.75 standardized units, with substantially higher variance on stairs than on flat ground.

\emph{Extraction.} Each leg signal is the body-frame foot position relative to nominal stance. The torso signal combines height above terrain, gravity orientation in a support frame fitted to the four feet, and base linear and angular velocities. Each signal is standardized using statistics of the dog data and projected onto its first principal oscillation axis within the window to obtain one scalar trajectory per part. Fore legs share one projection axis and hind legs share another, with lateral components of right legs mirrored to ensure left--right symmetry. Over a causal window of $H=51$ samples ending at the current frame, we locate the shared fundamental frequency $f_0$ by searching the summed spectral power of the four leg curves on a 0.02\,Hz grid over $[0.6, 4.0]$\,Hz, refining via parabolic log-power interpolation and three Newton steps on the joint two-harmonic residual. Given $f_0$, each part is fitted to the two-harmonic model in Eq.~\eqref{eq:two-harmonic} via weighted least squares with recency weights $w_i=0.5+0.5\,i/(H-1)$. During policy training, the phase-relation reward is updated every two control steps. On synthetic signals with known frequency, relative phases vary by less than $4\times10^{-16}$ cycles under a time shift.

\section{Analysis of the representations}\label{supp:sec:repr}

The representation analyses in Section~\ref{sec:res-repr} use retargeted dog recordings split by parent recording into 31 training, 7 validation, and 7 test recordings, preventing window leakage across splits, with windows of $H=51$ samples.

\emph{Invariance to shape augmentations.} Table~\ref{supp:tab:invariance} augments Table~\ref{tab:invariance} with a second per-part variant extracting the first principal component of a 12-dimensional per-leg state instead of body-frame foot position. Because body-height changes add only a vertical offset to body-frame foot trajectories, the foot-position phase map exhibits zero phase shift under height perturbations.

\begin{table}[H]
\centering
\caption{Mean absolute shift of the identity code under four timing-preserving shape augmentations of the dog test windows (cycles, lower is better).}
\label{supp:tab:invariance}
\begin{tabular}{lcccc}
\toprule
Representation & Foot lift & Stride length & Body height & Pitch/roll \\
\midrule
Per-part, leg principal component & 0.0115 & 0.0017 & 0.0017 & 0.0031 \\
Per-part, foot position (PRISM) & \textbf{0.0016} & \textbf{0.0004} & \textbf{0.0000} & \textbf{0.0022} \\
Whole-body FLD, $n_c=4$ & 0.0205 & 0.0059 & 0.0180 & 0.0357 \\
Whole-body FLD, $n_c=8$ & 0.0280 & 0.0068 & 0.0277 & 0.0356 \\
\bottomrule
\end{tabular}
\end{table}

\emph{Terrain-induced misclassification.} Rollouts are generated by a policy whose gait timing is fixed by a contact clock, sharing the action space of Section~\ref{sec:method-adapt} without the phase-relation reward, evaluated across difficulty levels 0, 3, and 6 on eight terrains, three gaits, and three speeds (32 robots for 15\,s per condition). We retain only windows whose foot-contact gait vector lies within 0.08 cycles of the commanded template. Table~\ref{supp:tab:misclass} reports the misclassification rate of a nearest-centroid classifier on hard terrains (ascending stairs, descending stairs, and discrete blocks). Using flat-ground robot centroids isolates purely terrain-induced confusion. Using dog template centroids introduces an additional $\sim$0.08-cycle morphology offset between dogs and the Go2, raising all rates while preserving the same ranking, with 30\% to 31\% error for per-part codes against 45\% to 58\% for the whole-body codes and non-overlapping 95\% confidence intervals.

\begin{table}[H]
\centering
\caption{Fraction of gait-correct windows on hard terrain that are assigned to another gait. In the column Terrain only, the centroids are taken from the flat-ground motion of the robot. In the columns With dog--robot offset, they are taken from the dog templates, with 95\% bootstrap confidence intervals over robots. VAE denotes a variational encoder in the style of LatentMimic.}
\label{supp:tab:misclass}
\begin{tabular}{lccc}
\toprule
 & Terrain only & \multicolumn{2}{c}{With dog--robot offset} \\
\cmidrule(lr){2-2}\cmidrule(lr){3-4}
Representation & Hard & Hard & 95\% CI \\
\midrule
FLD, $n_c=4$ & 0.297 & 0.470 & [0.454, 0.484] \\
FLD, $n_c=8$ & 0.440 & 0.453 & [0.441, 0.466] \\
VAE & 0.515 & 0.580 & [0.567, 0.593] \\
Per-part, leg principal component & 0.065 & \textbf{0.299} & [0.284, 0.314] \\
Per-part, foot position (PRISM) & \textbf{0.061} & 0.311 & [0.295, 0.327] \\
\bottomrule
\end{tabular}
\end{table}

\emph{Gait classification on flat ground.} On gait-correct flat-ground robot windows, with centroids from the dog templates, nearest-centroid misclassification is 27\% for per-part codes (26.6\% and 27.1\% across the two variants), compared with 46\% and 34\% for whole-body FLD ($n_c=4$ and $n_c=8$) and 51\% for the variational encoder. The residual error of the per-part codes stems from the morphology offset between dog and robot gait execution, which affects flat ground and complex terrain equally.

\section{Skill policy on flat ground}\label{supp:sec:skill}

\begin{figure}[H]
\centering
\includegraphics[width=\textwidth]{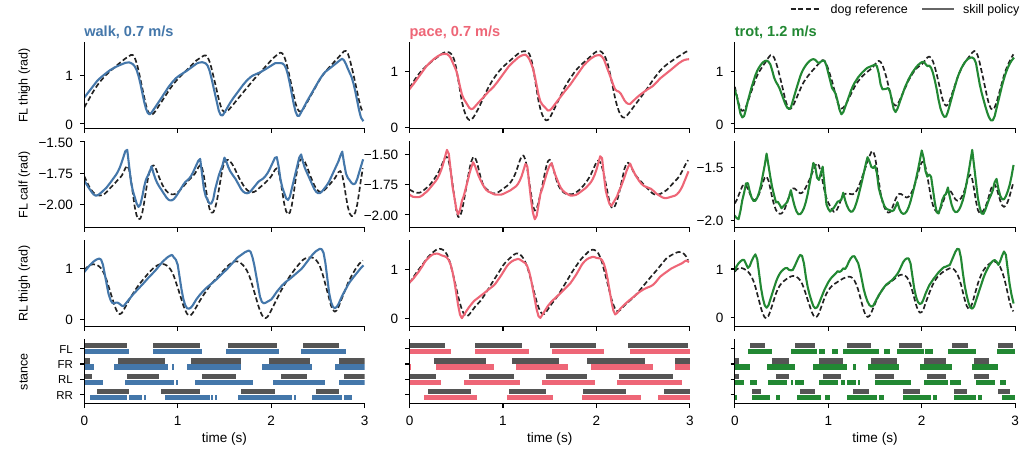}
\caption{Flat-ground skill-policy tracking of dog reference clips. Joint angles of the front-left thigh, front-left calf, and rear-left thigh over 3\,s for one clip per gait, alongside four-leg stance diagrams (gray for reference, color for robot). For each gait, the clip shown has the median tracking error across recorded segments of that gait.}
\label{supp:fig:tracking}
\end{figure}

Fig.~\ref{supp:fig:tracking} shows flat-ground reference tracking by the skill policy across all three gaits. Joint trajectories follow the retargeted dog clips with a mean absolute error of 0.09 to 0.14\,rad across all twelve joints while preserving the reference footfall order.

\section{Additional simulation results}\label{supp:sec:results}

\emph{Results per gait and per speed.} Tables~\ref{supp:tab:pergait} and~\ref{supp:tab:trotspeed} resolve the comparison of Table~\ref{tab:main} by gait and by speed. On the stairs of level 6, the gait match of PRISM averaged over the three gaits is 0.61, against 0.27 for LatentMimic, 0.14 for MPR, and 0.09 for conditional AMP.

\begin{table}[H]
\centering
\caption{Gait match and JointSuccess per commanded gait at level 6 (mean over seeds and over the three speeds of each gait). The row Dogs gives the gait match of the strides of the dogs themselves.}
\label{supp:tab:pergait}
\begin{tabular}{lcccccc}
\toprule
 & \multicolumn{3}{c}{Gait match} & \multicolumn{3}{c}{JointSuccess} \\
\cmidrule(lr){2-4}\cmidrule(lr){5-7}
Method & Walk & Pace & Trot & Walk & Pace & Trot \\
\midrule
Dogs & 0.77 & 1.00 & 0.86 & -- & -- & -- \\
PRISM teacher & 0.90 & 0.70 & 0.89 & 0.80 & 0.67 & 0.77 \\
Conditional AMP & 0.32 & 0.03 & 0.67 & 0.05 & 0.00 & 0.44 \\
LatentMimic & 0.28 & 0.00 & 0.75 & 0.09 & 0.00 & 0.52 \\
MPR & 0.01 & 0.30 & 0.00 & 0.00 & 0.00 & 0.00 \\
\bottomrule
\end{tabular}
\end{table}

\begin{table}[H]
\centering
\caption{Gait match of the trot command by speed.}
\label{supp:tab:trotspeed}
\begin{tabular}{llccc}
\toprule
Method & Terrain & 0.94\,m/s & 1.28\,m/s & 1.50\,m/s \\
\midrule
PRISM teacher & flat & 1.00 & 1.00 & 1.00 \\
PRISM teacher & all, level 6 & 0.83 & 0.91 & 0.92 \\
PRISM teacher & stairs, level 6 & 0.45 & 0.72 & 0.73 \\
Skill policy alone (no adaptation) & flat & 1.00 & 0.98 & 0.97 \\
Conditional AMP & flat & 0.97 & 1.00 & 1.00 \\
Conditional AMP & all, level 6 & 0.64 & 0.67 & 0.69 \\
Conditional AMP & stairs, level 6 & 0.24 & 0.20 & 0.18 \\
\bottomrule
\end{tabular}
\end{table}

\emph{Results per seed.} Table~\ref{supp:tab:perseed} lists the results of the individual training seeds.

\begin{table}[H]
\centering
\caption{Results per seed at level 6.}
\label{supp:tab:perseed}
\begin{tabular}{llc}
\toprule
Method & Metric & Seeds 1, 2, \dots \\
\midrule
PRISM teacher & Success & 0.999, 0.987, 0.974, 0.997, 0.980 \\
PRISM teacher & Gait match & 0.881, 0.822, 0.835, 0.784, 0.826 \\
PRISM teacher & TF$_{\text{phase}}$ & 0.905, 0.845, 0.884, 0.870, 0.888 \\
PRISM teacher & JointSuccess & 0.795, 0.670, 0.754, 0.732, 0.776 \\
MPR & Gait match & 0.132, 0.028, 0.153 \\
MPR & JointSuccess & 0.000, 0.002, 0.000 \\
\bottomrule
\end{tabular}
\end{table}

\emph{Sensitivity to the style parameter.} Table~\ref{supp:tab:sweep} details the hyperparameter sweep plotted in Fig.~\ref{fig:pareto}a. Each method is varied along its own style parameter, namely the gait-reward weight for PRISM, style weight for conditional AMP, latent-mimic weight for LatentMimic, and joint-residual penalty for MPR. Standard settings match Table~\ref{tab:main} (averaged across seeds), while swept settings use one training seed each.

\begin{table}[H]
\centering
\caption{Success rate and gait match at level 6 for the settings of the style parameter of each method (Fig.~\ref{fig:pareto}a). For MPR, the weight is the magnitude of the penalty on the joint residual.}
\label{supp:tab:sweep}
\begin{tabular}{llcc}
\toprule
Method & Weight & Success & Gait match \\
\midrule
PRISM & 0.25 & 0.996 & 0.647 \\
 & 0.5 & 0.999 & 0.676 \\
 & 1 (standard) & 0.987 & 0.829 \\
 & 2 & 0.886 & 0.892 \\
\midrule
Conditional AMP & 0.5 & 1.000 & 0.010 \\
 & 1 (standard) & 1.000 & 0.340 \\
 & 2 & 0.950 & 0.334 \\
\midrule
LatentMimic & 0.5 & 1.000 & 0.313 \\
 & 1 (standard) & 0.999 & 0.344 \\
 & 2 & 0.996 & 0.332 \\
 & 4 & 0.975 & 0.325 \\
\midrule
MPR & 0.03 & 0.995 & 0.183 \\
 & 0.1 (standard) & 0.996 & 0.104 \\
 & 0.3 & 0.988 & 0.220 \\
 & 1 & 0.746 & 0.018 \\
\bottomrule
\end{tabular}
\end{table}

\emph{Long staircase.} Because the standard curriculum cells contain short stair flights between platforms, we also constructed a sustained eight-step staircase with 15\,cm risers (the curriculum maximum) connecting two flat landings. Robots ascend and descend this staircase under every command of the main protocol (Table~\ref{supp:tab:staircase}).

\begin{table}[H]
\centering
\caption{Sustained eight-step staircase with 15\,cm risers, traversed upward and downward. Success measures the fraction of trials reaching the opposite landing without falling, and gait match is evaluated over flight strides (mean $\pm$ standard deviation across seeds).}
\label{supp:tab:staircase}
\begin{tabular}{lcc}
\toprule
Method & Success & Gait match \\
\midrule
MPR & 0.992 $\pm$ 0.007 & 0.11 $\pm$ 0.05 \\
LatentMimic & 0.998 $\pm$ 0.003 & 0.24 $\pm$ 0.02 \\
Conditional AMP & 1.000 $\pm$ 0.000 & 0.03 $\pm$ 0.01 \\
\textbf{PRISM} & 0.996 $\pm$ 0.004 & \textbf{0.53 $\pm$ 0.04} \\
\bottomrule
\end{tabular}
\end{table}

\emph{Transitions onto and off stairs.} In the corridor benchmark (Fig.~\ref{fig:corridor}), PRISM's stair phase error is 0.04 cycles for walk, 0.07 for pace, and 0.06 for trot, whereas every baseline incurs a worst-gait error between 0.21 and 0.32 cycles. After exiting the stairs, PRISM returns to its flat-ground phase error within 0.54 to 0.74\,s across all three gaits.

\emph{Rhythm, energy, and joint loads.} Table~\ref{supp:tab:energy} supplements Table~\ref{tab:quality} with seed-wise standard deviations for the cost of transport. Averaged across all eight terrain types, PRISM matches the stride frequency of the dogs within 0.5\%, compared with 13\% to 105\% for the baselines. Its average cost of transport is 0.71, on par with LatentMimic and conditional AMP and 16\% lower than MPR, while its peak joint torque is 28.5\,N\,m compared with at least 29.6\,N\,m across baselines.

\begin{table}[H]
\centering
\caption{Cost of transport on the stairs of level 6 and its increase from flat ground to stairs (mean $\pm$ standard deviation over seeds).}
\label{supp:tab:energy}
\begin{tabular}{lcc}
\toprule
Method & Cost of transport on stairs & Increase from flat ground (\%) \\
\midrule
B0 (no prior) & 1.240 $\pm$ 0.259 & 60.5 $\pm$ 21.4 \\
CPG-dog & 1.849 $\pm$ 0.276 & 84.1 $\pm$ 34.7 \\
MPR & 0.997 $\pm$ 0.045 & 29.8 $\pm$ 7.9 \\
LatentMimic & 0.776 $\pm$ 0.021 & 17.7 $\pm$ 4.2 \\
Conditional AMP & 0.904 $\pm$ 0.053 & 47.7 $\pm$ 8.1 \\
\textbf{PRISM} & \textbf{0.774 $\pm$ 0.010} & \textbf{14.3 $\pm$ 2.3} \\
\bottomrule
\end{tabular}
\end{table}

\section{Baselines}\label{supp:sec:baselines}

\emph{MPR.} Starting from a Go2 reproduction of MPR~\citep{zhang2025mpr} on its original goal-reaching benchmark, we replace goal tracking with velocity commands while retaining all method-specific components. In the main evaluation, MPR uses its original $\pm0.25$\,rad residual bound while PRISM uses $\pm0.5$\,rad. Retraining MPR with $\pm0.5$\,rad (one seed) yields a success rate of 0.991, gait match of 0.035, and JointSuccess of 0.00 at level 6, compared with 0.996, 0.132, and 0.00 for the same seed at $\pm0.25$\,rad. Keeping the tighter bound therefore favors MPR.

\emph{CPG-dog.} Following CPG-RL and AllGaits~\citep{bellegarda2022cpgrl,bellegarda2024allgaits}, coupled Hopf oscillators run with the phase offsets of the dog templates, driving a pattern-formation layer fitted to the dog data per gait and speed, while an RL policy modulates the oscillators and adds joint residuals. Because the pattern-formation layer is fitted to flat-ground motion and adapted only via amplitude scaling and bounded residuals, CPG-dog achieves the lowest terrain traversal success among all baselines.

\emph{LatentMimic, direction of latent divergence.} LatentMimic~\citep{wang2026latentmimic} proceeds from flat-ground style imitation to terrain adaptation using a task reward and style anchor. Its style reward takes the form $\exp(-0.01\,D)$, where $D$ is the Kullback--Leibler divergence between the robot's and reference's window latent distributions. Using the fine-tuned baseline encoder on dog data, we compared both KL directions across five candidate windows relative to a commanded reference window, namely 3-frame and 10-frame lags, another stride of the same gait, a different gait, and standing still (Table~\ref{supp:tab:lmdir}, median reward averaged over gaits). Under forward KL (reference $\rightarrow$ robot), standing windows outscore every walking window beyond a few frames of lag because their broad latent variance covers the reference distribution. Consequently, the style stage trained with forward KL stood still (mean forward speed below 0.01\,m/s under commands of 0.67 to 1.24\,m/s). Under reverse KL (robot $\rightarrow$ reference), standing receives the lowest score and the style stage walks.

\begin{table}[H]
\centering
\caption{Median latent mimic reward for different candidate windows.}
\label{supp:tab:lmdir}
\begin{tabular}{lccccc}
\toprule
Divergence & Lag 3 & Lag 10 & Same gait & Other gait & Standing \\
\midrule
reference $\rightarrow$ robot & 0.74 & 0.15 & 0.11 & 0.14 & \textbf{0.52} \\
robot $\rightarrow$ reference (used) & 0.74 & 0.15 & 0.11 & 0.09 & 0.07 \\
\bottomrule
\end{tabular}
\end{table}

\emph{LatentMimic, flat-ground fidelity of the style stage.} Table~\ref{supp:tab:lmfid} compares the style stage with the tracking errors reported for LatentMimic in its original paper (pace and trot), measured over 15\,s with 96 robots per gait at the commanded speeds of the main evaluation.

\begin{table}[H]
\centering
\caption{Flat-ground fidelity of the re-implemented LatentMimic style stage.}
\label{supp:tab:lmfid}
\begin{tabular}{lccccc}
\toprule
 & \multicolumn{3}{c}{Re-implementation} & \multicolumn{2}{c}{Original paper} \\
\cmidrule(lr){2-4}\cmidrule(lr){5-6}
 & Walk & Pace & Trot & Pace & Trot \\
\midrule
Joint-angle error & 0.048 & 0.053 & 0.063 & 0.139 & 0.147 \\
Joint-velocity error & 4.5 & 5.1 & 7.9 & 9.6 & 16.0 \\
Forward speed / command (m/s) & 0.55 / 0.67 & 0.51 / 0.74 & 0.84 / 1.24 & -- & -- \\
Gait match & 0.51 & 0.30 & 0.73 & -- & -- \\
\bottomrule
\end{tabular}
\end{table}

\section{Real-world experiments}\label{supp:sec:real}

\emph{Commanded speeds.} On the staircase (E2), the walk is commanded at 0.89\,m/s, the pace at 0.74\,m/s, and the trot at 0.94\,m/s. On the course of slope, gravel, and sand (E3) and with the payload (E4), the walk is commanded at 0.45\,m/s, the pace at 0.55\,m/s, and the trot at 0.94\,m/s.

\begin{figure}[t]
\centering
\includegraphics[width=0.84\textwidth]{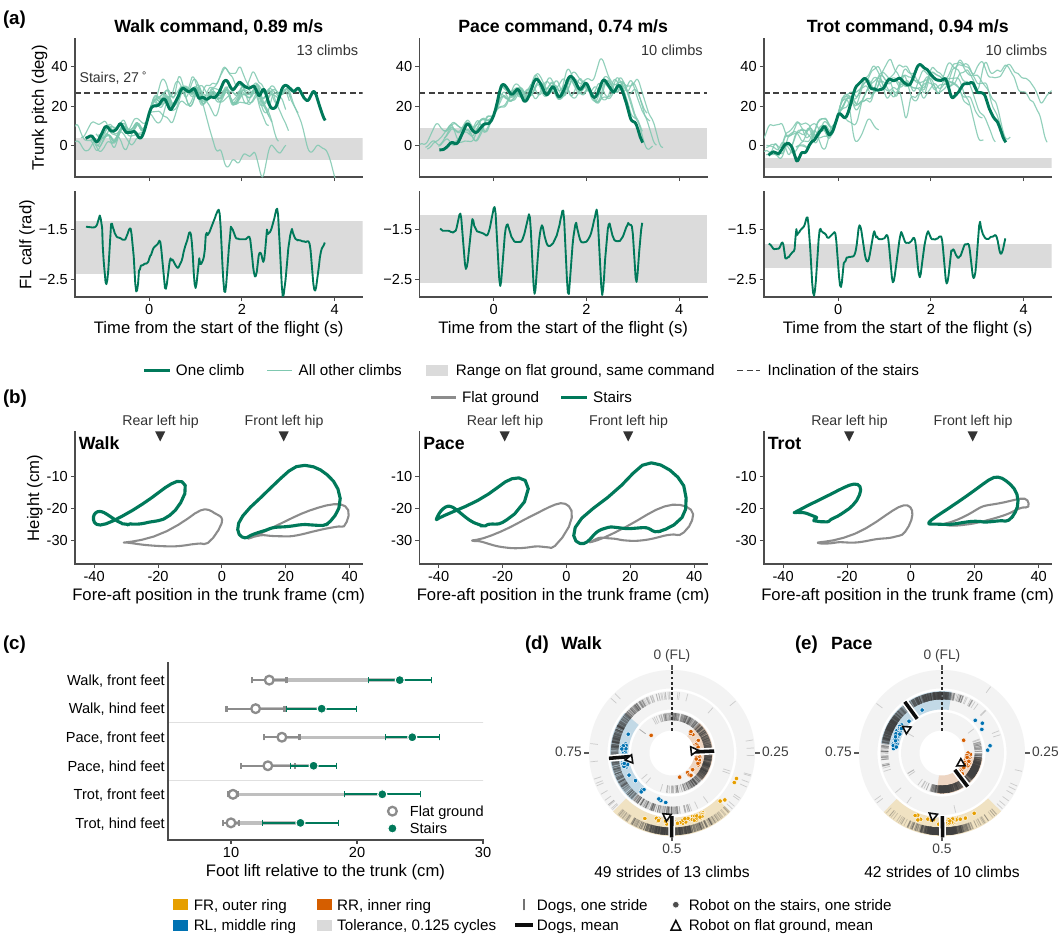}
\caption{Real-world performance on the 20\,cm-riser staircase. (a) Top row shows trunk pitch during climbs across all three gaits (positive pitch lifts the front of the trunk), with one climb in bold, remaining climbs as thin curves, the flat-ground pitch band shaded in gray, and the stair slope dashed. Time $t=0$ marks the instant trunk pitch first exceeds 15$^\circ$, which we take as the start of the flight. Bottom row shows the front-left (FL) calf joint angle for the bold climb against its flat-ground range. (b) Mean side-view paths of the front-left and rear-left feet in the trunk frame (robot facing right) on flat ground and on stairs, with triangles marking hip fore--aft positions. (c) Vertical foot excursion in the trunk frame per stride (mean $\pm$ standard deviation). (d, e) Walk and pace inter-limb phases on the stair flight plotted on the dials of Fig.~\ref{fig:realonboard}b, with inner dots marking individual flight strides and inner triangles marking flat-ground means.}
\label{supp:fig:realstairs}
\end{figure}

\emph{Staircase.} Fig.~\ref{supp:fig:realstairs} extends Fig.~\ref{fig:realstairs} by the pitch of the trunk and by the trot command.

\emph{Stride regularity.} In the joint-encoder recordings (Table~\ref{tab:realonboard}), the robot executes strides more consistently than the animals, exhibiting inter-limb phase standard deviations of at most 0.02 cycles compared with 0.04 to 0.13 cycles in the dog data, reflecting the locked stride clock.

\emph{Video-derived touchdown phases.} Table~\ref{supp:tab:real} compares mean touchdown phases extracted from fixed-camera videos against the dog templates. Deviations average 0.03 cycles and never exceed 0.09 cycles. Every phase across all trials falls within the gait-match tolerance, and every run lies closer to its commanded gait template than to either alternative gait. These differences are comparable to the inter-stride standard deviations of the dogs, 0.03 to 0.10 cycles (Table~\ref{tab:templates}), and lie near single-frame video resolution.

\begin{table}[H]
\centering
\caption{Touchdown phases on the real robot on flat ground, in stride cycles relative to the front-left foot. The values are means over the strides that the fixed camera captures, for the runs with at least three complete strides in view. The rows marked Dogs repeat the gait templates of Table~\ref{tab:templates}.}
\label{supp:tab:real}
\begin{tabular}{llcccc}
\toprule
Gait & Source & Strides & FR & RL & RR \\
\midrule
Walk & Dogs & 733 & 0.50 & 0.78 & 0.28 \\
 & Robot, 0.45\,m/s & 6 & 0.50 & 0.78 & 0.25 \\
 & Robot, 0.67\,m/s & 4 & 0.56 & 0.76 & 0.29 \\
\midrule
Pace & Dogs & 956 & 0.50 & 0.95 & 0.44 \\
 & Robot, 0.55\,m/s & 6 & 0.56 & 0.86 & 0.38 \\
 & Robot, 0.74\,m/s & 6 & 0.46 & 0.88 & 0.41 \\
\midrule
Trot & Dogs & 314 & 0.50 & 0.55 & 0.07 \\
 & Robot, 0.94\,m/s & 3 & 0.51 & 0.57 & 0.08 \\
\bottomrule
\end{tabular}
\end{table}